\documentclass[10pt,twocolumn,letterpaper]{article}
\usepackage[pagenumbers]{cvpr}
\usepackage[T1]{fontenc}
\usepackage[utf8]{inputenc}
\usepackage[expansion=false]{microtype}
\usepackage{xurl}
\definecolor{cvprblue}{rgb}{0.21,0.49,0.74}
\usepackage[pagebackref,breaklinks,colorlinks,allcolors=black,hypertexnames=false]{hyperref}
\def\confName{CVPR}
\def\confYear{2027}
\DeclareUnicodeCharacter{03B1}{\ensuremath{\alpha}}
\DeclareUnicodeCharacter{03B2}{\ensuremath{\beta}}
\DeclareUnicodeCharacter{0394}{\ensuremath{\Delta}}
\DeclareUnicodeCharacter{2113}{\ensuremath{\ell}}
\DeclareUnicodeCharacter{2208}{\ensuremath{\in}}
\DeclareUnicodeCharacter{2212}{\ensuremath{-}}
\DeclareUnicodeCharacter{2264}{\ensuremath{\leq}}
\DeclareUnicodeCharacter{2265}{\ensuremath{\geq}}
\DeclareUnicodeCharacter{00D7}{\ensuremath{\times}}
\DeclareUrlCommand\modelid{\urlstyle{same}}
\hypersetup{pdftitle={How Visual Encoder Features Shape Interpretations of Ambiguous Figures},pdfauthor={Junfei Lin, Jiehui Qian},pdfsubject={Visual features and ambiguous figure interpretation},pdfkeywords={}}
\title{How Visual Encoder Features Shape Interpretations of Ambiguous Figures}
\author{Junfei Lin$^{1}$\qquad Jiehui Qian$^{1}$\thanks{Corresponding author: \href{mailto:qianjh3@mail.sysu.edu.cn}{qianjh3@mail.sysu.edu.cn}; Tel.: +86-20-39335297.}\\[0.4em]
\normalsize $^{1}$Department of Psychology, Sun Yat-sen University,\\
\normalsize Guangzhou 510006, China}
\usepackage{caption,array,calc,multicol}
\DeclareUnicodeCharacter{03B4}{\ensuremath{\delta}}
\DeclareUnicodeCharacter{03C1}{\ensuremath{\rho}}
\DeclareUnicodeCharacter{2081}{\ensuremath{_1}}
\DeclareUnicodeCharacter{2082}{\ensuremath{_2}}
\DeclareUnicodeCharacter{2084}{\ensuremath{_4}}
\DeclareUnicodeCharacter{2074}{\ensuremath{^4}}
\DeclareUnicodeCharacter{207B}{\ensuremath{^-}}
\DeclareUnicodeCharacter{1D2C}{\ensuremath{^A}}
\DeclareUnicodeCharacter{1D2E}{\ensuremath{^B}}
\begin{document}
\maketitle
\begin{abstract}
Ambiguous figures offer a way to examine how features in the vision
transformer (ViT) visual encoder contribute to competing interpretations
in vision-language models (VLMs). We analyzed nine VLM configurations
across 13 stimulus families using layerwise sparse autoencoders (SAEs).
Unambiguous control images identified feature pools associated with each
interpretation. We traced these pools across visual layers, ranked
features by their standardized activation on an anchor image, and
compared steering and ablation of Top1, Rank2+3, and Top3. We then
tested the fixed Top3 features on 20 within-family variants. Across 117
model--family pairs, responses were detected in 114 pairs for
interpretation A and 116 for B. First coactivation occurred in the
middle third in 68/114 pairs, whereas joint activity peaked in the deep
third in 96/114. Top3 steering and ablation produced effects in the
expected directions in 93/116 and 98/116 anchor pairs. Rank2+3 exceeded
Top1 in 75/116 steering and 80/116 ablation comparisons. After averaging
over variants, both interventions retained positive effects in 104/116
pairs. These findings placed the coexistence of
interpretation-associated features before visual readout and showed that
features beyond the highest-ranked feature contributed to VLM responses.
\end{abstract}

\begin{figure*}[!t]

\centering
\includegraphics[width=0.80\textwidth]{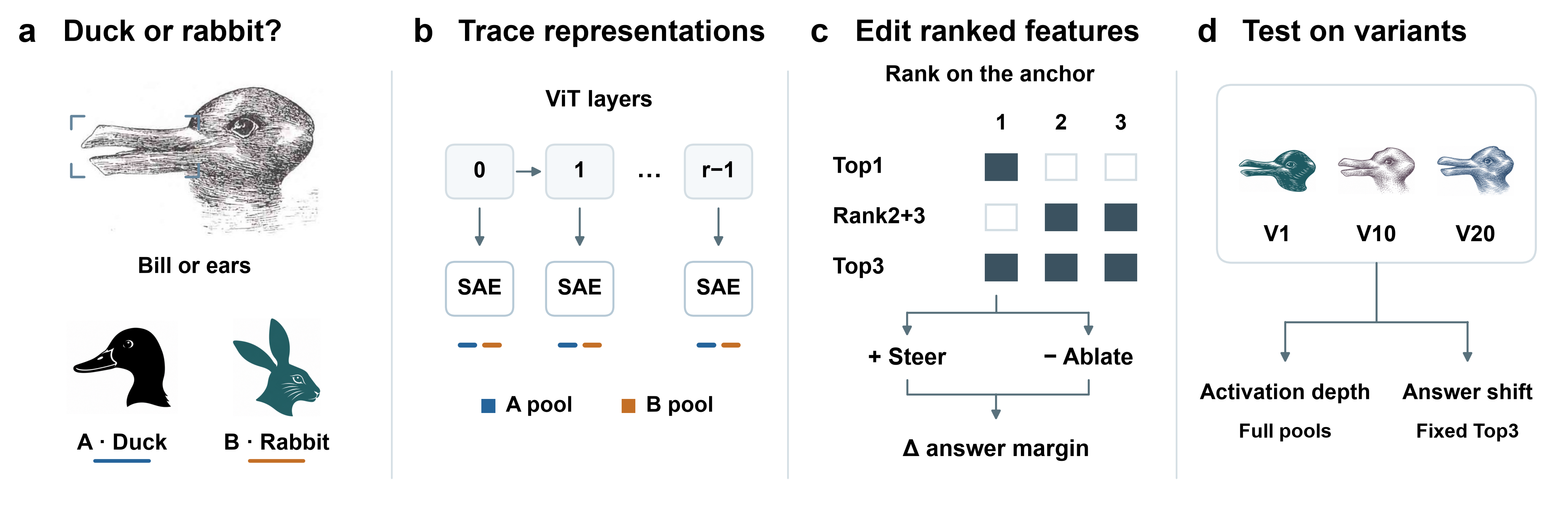}
\caption{Tracing and intervening on competing visual interpretations.
(a) The duck/rabbit anchor supported two interpretations, labeled A and
B. Unambiguous control images identified the corresponding SAE feature
pools. (b) Full-pool responses were measured using the SAE for each
visual layer preceding the readout block. (c) Anchor-image activation
determined Top1, Rank2+3, and Top3. Steering and ablation tested their
effects on the logit margin (the ``answer margin'' in the diagram). (d)
Twenty within-family variants tested activation depths using the full
pools and intervention effects using fixed anchor-selected Top3
features.}
\label{fig:1}

\end{figure*}

\section{Introduction}

Visual recognition organizes image cues into meaningful interpretations,
yet the same input can support different interpretations. The
duck/rabbit figure illustrates this ambiguity: the same contour can be
perceived as either a duck or a rabbit. Holding the ambiguous image
fixed allows us to examine how a visual encoder represents competing
interpretations and how these representations contribute to a
VLM\textquotesingle s response.

Prior studies showed that prompts and label wording shifted VLM
interpretations of ambiguous figures \cite{panagopoulou2024evaluating}. However, a preference for
one interpretation did not imply that the visual encoder represented
that interpretation alone. Features associated with both interpretations
remained active at visual readout \cite{agate2026vision}, and ablating
interpretation-associated image tokens reduced the output probability of
the corresponding interpretation \cite{takatsuki2026mllms}. These findings linked visual
representations to VLM responses, but left their emergence within the
visual encoder unresolved. We examined where interpretation-associated
features first appeared, where they coactivated, and how their joint
responses changed across ViT layers \cite{dosovitskiy2020image}.

We also examined how individual features and feature groups influenced
interpretation selection. If both interpretations were represented
before readout, which features shifted the model's response toward
either interpretation? We compared the effects of the highest-ranked
feature with those of lower-ranked features and asked whether their
relative effects varied across visual layers. We combined layerwise SAE
analysis with feature interventions across nine VLM configurations and
13 stimulus families (Fig.~\ref{fig:1}). Unambiguous control images identified
features associated with each interpretation. We traced their first
activation, coactivation, and joint-response peaks before visual
readout.

We ranked features by their standardized activation on each anchor image
and intervened on Top1, Rank2+3, and Top3. Steering and ablation tested
whether these groups shifted the logit margin in the expected semantic
directions and whether their effects differed across visual layers.

Within-family variants tested the stability of the layerwise patterns
and of interventions using fixed anchor-selected features. Comparisons
across model configurations assessed which patterns persisted across
visual encoders and language backbones.

Together, our layerwise analyses and feature interventions link a VLM's
interpretation preference to visual features before readout. The
layerwise measurements let us examine the model's final report alongside
visual information associated with the unreported interpretation. The
interventions then test how individual features and feature groups
influence the model's preference between the two interpretations. This
provides mechanistic evidence for how visual features contribute to a
VLM's response when the same image supports competing interpretations.

\section{Related Work}

\textbf{Competing interpretations and interpretation selection.}
Previous studies of ambiguous images showed that the model's reported
interpretation varied with the visual input, the prompt, and label
wording \cite{panagopoulou2024evaluating}. Features associated with both interpretations could remain
active at the visual readout layer even when the final caption expressed
only one interpretation
\cite{agate2026vision}. In the
language model, ablating image tokens associated with one interpretation
reduced the output probability of the corresponding interpretation label
\cite{takatsuki2026mllms}. These findings linked visual representations to the model's
final report through evidence from visual readout and subsequent
language processing. We extended the analysis to earlier visual layers
to examine where interpretation-associated features first became active
and where the two feature pools coactivated.

\textbf{Identification and semantic analysis of visual features.}
Identifying the visual content encoded by internal features is essential
for studying competing interpretations. Previous work compared regions
that activated CNN units with annotated regions to identify what the
units responded to \cite{bau2017network}. Another approach used example images to learn concept directions
in model representations
\cite{kim2018interpretability}. SAEs learn sparse features directly from model activations.
These features can span multiple original units and require no
predefined concept labels. Visual SAEs were used to localize concepts
within images and compare concept responses before and after model
adaptation
\cite{lim2025sparse}. Images that most strongly activated SAE features showed
greater semantic consistency than those that most strongly activated the
original units \cite{pach2026sparse}. We used layerwise SAEs and unambiguous control images for each
interpretation to identify interpretation-associated features and
compare their responses across visual layers.

\textbf{SAE-based feature interventions.} Feature responses indicate
what activates a feature. Comparing model outputs before and after an
intervention tests whether the feature affects the response. In CLIP
image classification, retaining or suppressing selected SAE features
changed classification accuracy
\cite{lim2025sparse}. In vision-language generation, editing SAE features in
the CLIP encoder changed whether LLaVA mentioned target concepts in its
outputs \cite{pach2026sparse}.
In their concept steering tests,
Zhao et al.~\cite{zhao2026sae++} found
that steering concept groups was more effective at inserting or
suppressing target concepts than steering the best individual feature.
For competing interpretations, we compared the effects of Top1 and other
feature groups on the logit margin across visual layers. We also used
fixed Top3 features selected from each anchor to test whether
intervention effects held across within-family variants.

\section{Methods}

\subsection{Stimuli and Feature Selection}

We constructed 13 stimulus families, each with one ambiguous anchor
image supporting interpretations A and B. Each family contained 20
unambiguous control images per interpretation (40 controls in total) and
20 ambiguous variant images.

Control images identified interpretation-associated features. Anchor
images supported layerwise analysis and feature ranking for
intervention. Variants tested whether the layerwise patterns and
intervention effects extended to other ambiguous images within the same
family.

Feature selection was performed for each model, layer, and stimulus
family. Each layerwise SAE was trained on patch representations from
200,000 CC3M images \cite{sharma2018conceptual}, with 65,536 dictionary features and TopK
sparsification \cite{gao2025scaling}. At each spatial position, the 32 largest
encoding coefficients were retained and the others were set to zero. A
feature\textquotesingle s reconstruction contribution was its
coefficient multiplied by its decoder direction. SAE parameters remained
fixed during feature selection, representational analysis, and
intervention.

We extracted patch-level SAE activations for the 40 control images. For
screening, a feature\textquotesingle s image-level response was its
maximum positive activation across spatial positions, or zero if no
positive activation was present. This measured its strongest local
response in each image.

For each feature, we compared all 20 × 20 = 400 cross-class image pairs.
An A-side response greater than, equal to, or smaller than the B-side
response received a score of 1, 0.5, or 0. The mean score gave the AUROC
with A as the positive class. Features with AUROC ≥ 0.99 entered the
A-associated feature pool; those with AUROC ≤ 0.01 entered the
B-associated feature pool. The full pools supported the layerwise
analyses on anchors and variants.

For intervention, we standardized each feature\textquotesingle s
anchor-image screening response using its mean and standard deviation
across the 40 controls. We ranked features within each
interpretation-specific pool. The first-ranked feature formed Top1; the
second and third formed Rank2+3; and all three formed Top3. Anchor-image
interventions compared these groups. Variant interventions used the same
fixed Top3 feature identities selected from the anchor.

\subsection{Layerwise Representations}

Using the full A- and B-associated feature pools, we measured layerwise
mean absolute responses. For image x and visual layer ℓ, we averaged
absolute SAE coefficients across all spatial positions and all features
in the corresponding pool:

\begin{equation}
a_{\ell }^{s}(x) = \frac{1}{P_{\ell }|F_{\ell }^{s}|}\sum_{p = 1}^{P_{\ell }}{\sum_{j \in F_{\ell }^{s}}^{}{|z_{\ell pj}(x)|}}
\label{eq:1}
\end{equation}

Here, s ∈ \{A, B\}, \(F_{\ell }^{s}\) denotes the feature pool,
\(P_{\ell }\) the number of spatial positions, and
\(z_{\ell pj}(x)\) the activation of feature j at position p.
Unlike the maximum positive response used for screening, this measure
summarized the response magnitude of an entire pool. Absolute values
prevented cancellation between coefficients of opposite signs. Each
image yielded two layerwise curves, corresponding to interpretations A
and B, respectively.

For each interpretation, the first layer with a nonzero pool response
defined the first-activation layer. The earliest layer with nonzero
responses on both sides defined the first coactivation layer.

A high joint response should reflect strong responses from both pools.
For image \(x\) at visual layer \(\ell\), we therefore
defined the joint response as the smaller of the two pool responses:

\begin{equation}
c_{\ell }(x) = \min\{ a_{\ell }^{A}(x), a_{\ell }^{B}(x)\}.
\label{eq:2}
\end{equation}

The layer at which \(c_{\ell }(x)\) was largest was the joint-peak
layer. All depth measures excluded the visual readout layer and
subsequent layers.

The control-defined pools remained fixed across anchors and variants. We
compared their first-activation layers, first coactivation layers, and
joint-peak layers across images.

Across-model comparisons used normalized depth ℓ/(L − 1), where L was
the number of analyzed pre-readout layers and indexing began at zero.
Shallow, middle, and deep referred to thirds of this normalized depth
range.

\subsection{Feature Steering and Ablation}

We performed steering and ablation on Top1, Rank2+3, and Top3 at
individual visual layers. Each intervention targeted one
interpretation-specific group at one layer, after which the model
continued its forward computation. Each edited output was compared with
the unedited baseline for the same image and prompt.

For steering, we summed the selected SAE decoder directions and applied
L2 normalization to obtain the unit direction
\(\hat{d}_{\ell }^{s}\). We added
α\(\hat{d}_{\ell }^{s}\) only at positions where at least one
selected feature had a positive activation. Thus, α controlled the
perturbation magnitude at each edited position.

For ablation, we subtracted a proportion β of the selected
features\textquotesingle{} decoder contributions, preserving the signs
of their actual coefficients. With selected feature set
\(T_{\ell }^{s}\), representation \(h_{\ell p}\), and
decoder direction \(d_{\ell j}\), the operations were:

\begin{equation}
h_{\ell p}^{(\mathrm{steer})} = h_{\ell p} + \alpha m_{\ell p}^{s}\hat{d}_{\ell }^{s}.
\label{eq:3}
\end{equation}

\begin{equation}
h_{\ell p}^{(\mathrm{abl})} = h_{\ell p} - \beta \sum_{j \in T_{\ell }^{s}}^{}{z_{\ell pj}d_{\ell j}}.
\label{eq:4}
\end{equation}

The mask \(m_{\ell p}^{s}\) was 1 where at least one selected
feature had a positive activation and 0 elsewhere. Full ablation (β = 1)
removed the selected features\textquotesingle{} complete decoder
contributions. The edited representations then passed through the
remaining model layers.

We measured intervention effects with a binary-choice logit margin. Each
image was evaluated twice with the interpretation order swapped. For
each order, \(r_{AB}\) or \(r_{BA}\) was the logit of answer option A
minus that of option B; option letters denoted the first and second
options in the prompt, not semantic interpretations.

We aligned the two orders to express preference for semantic
interpretation A over B:

\begin{equation}
M = \frac{r_{AB} - r_{BA}}{2},\qquad \Delta M = M_{\mathrm{edit}} - M_{\mathrm{base}}.
\label{eq:5}
\end{equation}

A larger M indicates a stronger preference for interpretation A; ΔM
measures the intervention-induced change. Alternative question formats
and outcome measures were examined in supplementary analyses.

We aligned effect signs with the target interpretation and intervention
type. Positive steering effects indicated movement toward the target;
positive ablation effects indicated movement away from it:

\begin{equation}
e_{\mathrm{steer}} = t_{s}\Delta M,\qquad e_{\mathrm{abl}} = - t_{s}\Delta M.
\label{eq:6}
\end{equation}

Here, s denotes the target semantic interpretation, with \(t_{A}\) = +1
and \(t_{B}\) = −1. Negative values indicated effects opposite to the
expected direction.

We compared direction-adjusted effects across feature groups on anchors
and tested fixed Top3 features on within-family variants. We used an
intermediate steering strength (α = 4) as a common reference and set β =
1 to remove the full selected decoder contribution. Supplementary
analyses examined other strengths.

\subsection{Feature Group Comparisons}

For each model, image, feature group, and intervention setting, we
averaged effects across available pre-readout layers and target
interpretations. Steering and ablation were averaged separately.
Positive, negative, and zero effects were retained. We also retained
side-specific effects and depth distributions to identify differences
obscured by the overall mean.

Group comparisons used the same layers and target interpretations where
Top1, Rank2+3, and Top3 were all available, with a common steering
strength or ablation proportion. Rank2+3 versus Top1 tested whether
lower-ranked features contributed and could exceed the top-ranked
feature. Top3 versus Rank2+3 tested the effect of adding Top1. Depth
comparisons used the 108 model--family pairs with data in both the
middle and deep thirds.

For variant tests, feature identities, target layers, interpretation
sides, and intervention strengths remained fixed to the anchor settings.
We calculated each variant\textquotesingle s mean effect, then averaged
across the 20 variants with equal image weights. We distinguished
individual model--variant effects from these model--family means.

\subsection{Comparing Visual Encoders and Language Models}

We compared nine configurations spanning visual encoders, language model
scales, and model families. Four Prismatic configurations \cite{karamcheti2024prismatic}
shared the Vicuna-v1.5-7B backbone \cite{zheng2023judging}. Their configuration IDs
were clip-224px+7b, dinov2-224px+7b, siglip-224px+7b, and in1k-224px+7b.

The visual encoders were CLIP \cite{radford2021learning}, DINOv2 with register tokens
\cite{darcet2024vision,oquab2023dinov2}, SigLIP \cite{zhai2023sigmoid}, and a supervised ViT-L/16 \cite{deng2009imagenet,dosovitskiy2020image,steiner2021train}.
The IN1K configuration used
\modelid{vit_large_patch16_224.augreg_in21k_ft_in1k}, pretrained on
ImageNet-21K and fine-tuned on ImageNet-1K. These configurations
differed in pretraining objectives and architectures; holding the
language backbone fixed did not isolate the effect of pretraining
objective alone.

We compared LLaVA-v1.6-Vicuna-7B and -13B \cite{liu2024llavanext}, using
\modelid{llava-hf/llava-v1.6-vicuna-7b-hf} and \modelid{llava-hf/llava-v1.6-vicuna-13b-hf}.
Both used the CLIP ViT-L/14-336 encoder \cite{radford2021learning}. The 13B model reused
the 7B model\textquotesingle s layerwise SAEs to maintain a common
feature decomposition reference. This comparison examined intervention
effects under a common visual architecture with different language model
scales.

The remaining configurations were LLaVA-OneVision-Qwen2-7B \cite{li2024llava,yang2024qwen2technicalreport},
Qwen3-VL-8B \cite{bai2025qwen3}, and InternVL3-8B \cite{zhu2025internvl3}. The experimental records
specified \modelid{llava-hf/llava-onevision-qwen2-7b-ov-hf},
\modelid{Qwen/Qwen3-VL-8B-Instruct}, and \modelid{OpenGVLab/InternVL3-8B}, respectively
\cite{li2024llava,zhu2025internvl3,bai2025qwen3}.

All configurations used the same stimulus set and analysis pipeline. We
compared normalized activation depths, intervention directions,
differences among feature groups, and stability across variants.

\section{Results}

Nine model configurations and 13 stimulus families yielded 117
model--family pairs. Each pair was evaluated using 40 unambiguous
control images. Overall accuracy was 92.8\% (4,344/4,680). The four
families with the lowest accuracy across models were Idaho map/face
(76.4\%), young man/old man (83.6\%), young woman/old woman (85.3\%),
and grimacing face/beggar (86.7\%). We retained all 13 families.

\subsection{Layerwise representations}

\begin{figure*}[t]
\centering
\includegraphics[width=\textwidth]{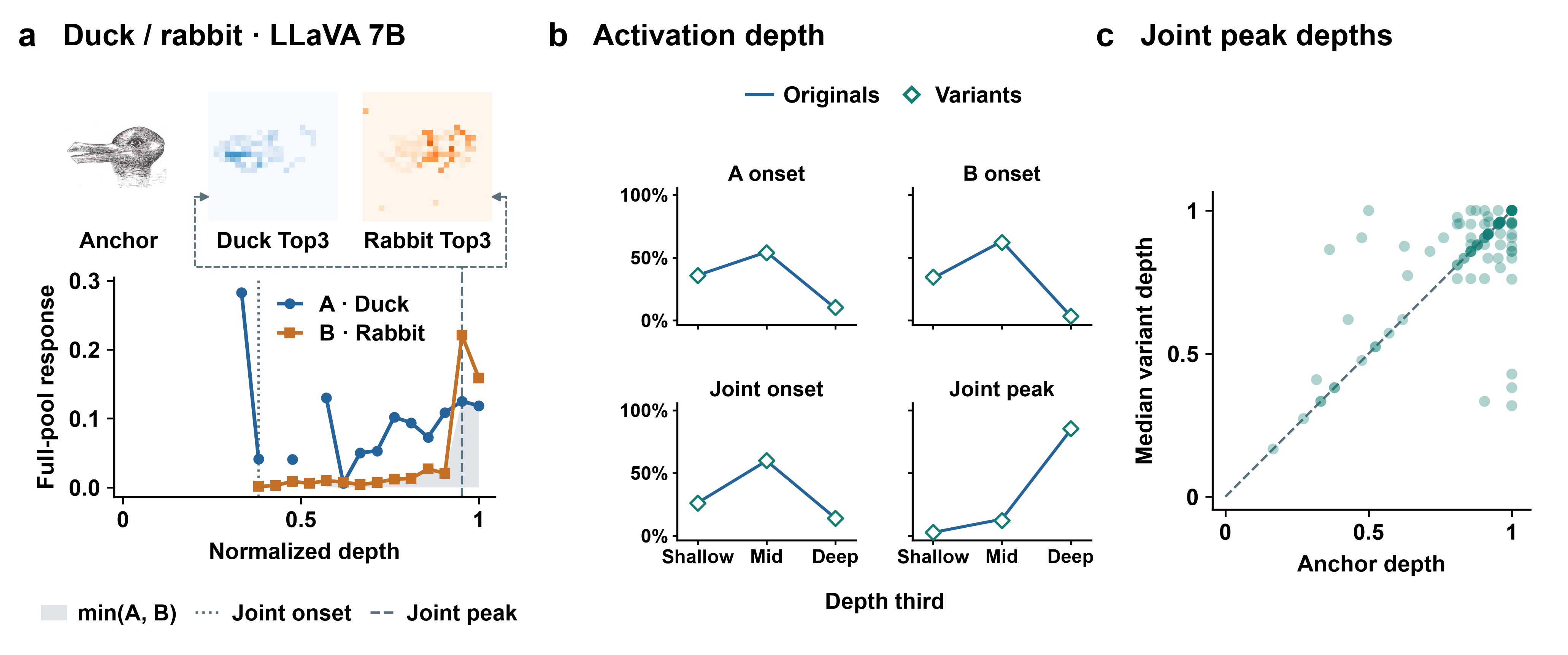}
\caption{Activation and joint-peak depths before visual readout. (a)
Duck/rabbit in LLaVA-v1.6-7B. Curves show full-pool mean absolute
responses; gray shading shows their minimum. Dotted and dashed lines
mark first coactivation and the joint peak. The maps show the mean of
per-feature min--max-normalized Top3 maps at the joint-peak layer.
Arrows from the dashed line point to the Duck Top3 and Rabbit Top3 maps.
(b) Shares of detected cases in the shallow, middle, and deep thirds for
first activation of A and B, first coactivation (``Joint onset''), and
the joint peak. Blue lines denote anchors (``Originals''); green open
diamonds denote within-family variant medians for each model--family
pair. (c) Each point compares an anchor\textquotesingle s joint-peak
depth with the median across its variants; darker regions indicate
overlapping points. The dashed diagonal denotes equal depths. Normalized
depth is the block index divided by the last analyzed pre-readout block
index; absent events were excluded from the corresponding distributions.}
\label{fig:2}
\end{figure*}

Features associated with both interpretations emerged before visual
readout, whereas joint activity peaked at greater depths (Fig.~\ref{fig:2}a,b).

Responses were detected in 114/117 pairs for A and 116/117 for B. The
median normalized first-activation depth was 0.381 for each
interpretation side. Among 114 pairs with responses on both sides, the
median depths of first coactivation and joint-peak were 0.429 and 0.917.
First coactivation fell in the middle third in 68/114 pairs, and the
joint peak fell in the deep third in 96/114. Absent responses occurred
mainly in the young man/old man and young woman/old woman families.

The two pools therefore did not activate exclusively at separate stages.
They began to coactivate before readout, and their joint responses
reached higher values at deeper layers.

The pattern persisted across within-family variants. Of 2,340
model--variant pairs, 2,297 showed coactivation. Median first
coactivation and joint-peak depths were again 0.429 and 0.917.

The median joint-peak layer for the variants matched the anchor in
67/114 model--family pairs. In 14 of these pairs, all 20 variants had
the same joint-peak layer as the anchor (Fig.~\ref{fig:2}c). The broad depth
pattern persisted despite variation in the exact peak layers. 

First coactivation occurred most often in the middle third for eight of
nine configurations. OneVision differed: 7/13 families first coactivated
in the shallow third. Across configurations, median joint-peak depths
ranged from 0.857 to 0.960. LLaVA-v1.6-7B and -13B shared the first
coactivation layer in 10/13 families and the joint-peak layer in 3/13;
each had deep-third joint peaks in 11/13 families.

Thus, exact layer locations varied across configurations, but
coactivation preceded the deeper joint-response peak in the overall
pattern.

\subsection{Effects of Feature Interventions}

\begin{figure*}[t]
\centering
\includegraphics[width=\textwidth]{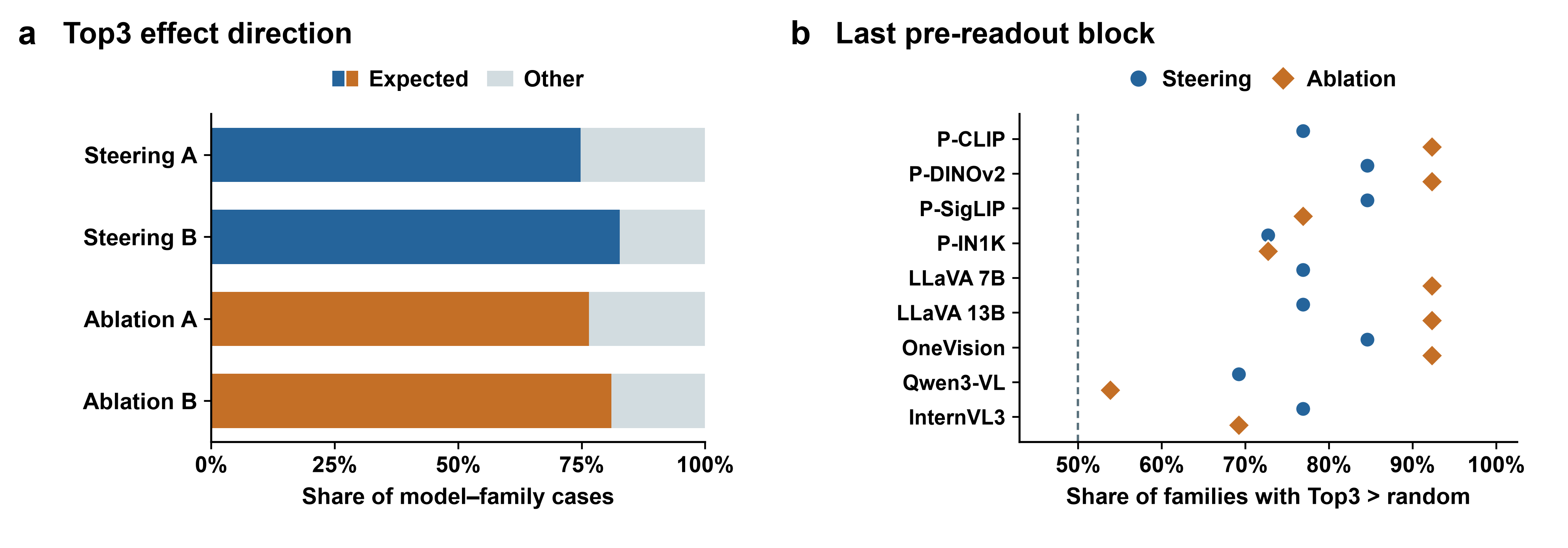}
\caption{Directional effects of Top3 interventions. (a) Shares of
model--family pairs with positive direction-adjusted effects: steering
toward A, 86/115; steering toward B, 96/116; ablation away from A,
88/115; and ablation away from B, 94/116. Gray denotes other outcomes.
(b) Each point shows the share of evaluable anchor families in which
Top3 produced a larger effect in the expected direction than the matched
random control at the last pre-readout block. The dashed line marks
50\%.}
\label{fig:3}
\end{figure*}

Top3 steering and ablation shifted the logit margin in the expected
directions in most evaluable pairs. At α = 4 and β = 1, steering favored
the target interpretation in 93/116 pairs, and ablation favored the
other interpretation in 98/116.

For A, steering and ablation had positive direction-adjusted effects in
86/115 and 88/115 pairs; for B, the counts were 96/116 and 94/116 (Fig.
3a). Denominators reflected side-specific availability of intervention
features. These results linked control-selected features to changes in
the logit margin for the corresponding interpretations.

Matched random-direction controls tested whether arbitrary hidden-state
perturbations could explain these effects. The controls covered 13
stimulus families at five visual depths and matched the edited patch
locations and the magnitude of the perturbation at each patch.

On anchor images, Top3 produced a larger effect in the expected semantic
direction than the matched random control in 64/97 model--family pairs
at the middle block and 90/115 at the last pre-readout block for
steering (α = 4). The corresponding ablation counts (β = 1) were 56/97
and 94/115. Figure~\ref{fig:3}b shows the last pre-readout comparison for each
model. At the last pre-readout block, Top3 exceeded matched random
directions in a majority of evaluable stimulus families for all nine
models under both interventions. This supports a role for the direction
of the perturbation in shifting the answer toward the expected
interpretation. Among the four Prismatic configurations, both steering
and ablation had positive mean effects in 11/13 anchor pairs for CLIP,
10/13 for SigLIP, 8/13 for DINOv2, and 6/12 for IN1K. The proportions
were higher for CLIP and SigLIP. CLIP and SigLIP used image--text
alignment \cite{radford2021learning,zhai2023sigmoid}, DINOv2 used visual self-supervision \cite{oquab2023dinov2},
and IN1K used classification supervision \cite{deng2009imagenet,steiner2021train}. Image--text
alignment may support correspondence between visual features and
language readout, but these comparisons did not separate pretraining
objectives from architectural and training differences.

Both LLaVA-v1.6-7B and -13B showed positive effects under both
operations in 11/13 anchor pairs. This comparison revealed no difference
in that proportion, although it did not rule out differences in effect
magnitude or other outcomes.

\subsection{Comparing Feature Groups}

\begin{figure*}[t]
\centering
\includegraphics[width=\textwidth]{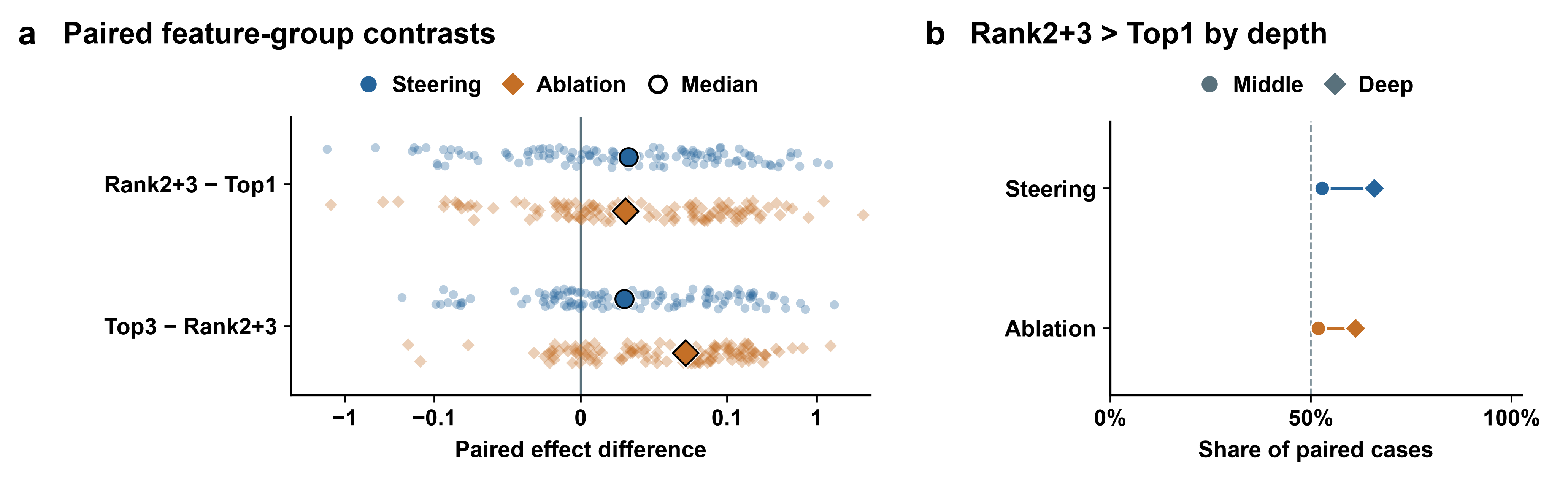}
\caption{Relative intervention effects of ranked feature groups. (a)
Each point is a model--family pair\textquotesingle s mean effect
difference, computed over layer--side conditions shared by all three
groups (n = 116 per intervention). The rows compare Rank2+3 with Top1
and Top3 with Rank2+3. Larger outlined markers denote medians; vertical
jitter separates overlapping points and has no quantitative meaning. The
horizontal axis is symmetric logarithmic, with a linear region from
−0.03 to 0.03. (b) Shares of the same 108 pairs in which Rank2+3
exceeded Top1 in the middle and deep thirds. Circles denote middle and
diamonds deep; connecting lines link the two shares. The dashed line
marks 50\%. Steering used α = 4; ablation used β = 1.}
\label{fig:4}
\end{figure*}

We first compared Top1 with Rank2+3 to test whether lower-ranked
features affected the logit margin. On matched layer--side conditions,
Rank2+3 exceeded Top1 in 75/116 steering comparisons (64.7\%) and 80/116
ablation comparisons (69.0\%). Rank2+3 was also positive in 68 and 76 of
these comparisons, respectively.

Adding Top1 increased the mean effect: Top3 exceeded Rank2+3 in 75/116
steering comparisons and 94/116 ablation comparisons (Fig.~\ref{fig:4}a). Features
beyond Top1 therefore contributed to the logit margin, while Top1 could
further increase the joint effect.

The relative effects varied with depth. Among the same 108 pairs with
data in both thirds, Rank2+3 exceeded Top1 under steering in 57/108
pairs (52.8\%) in the middle third and 71/108 (65.7\%) in the deep
third. Ablation counts increased from 56/108 (51.9\%) to 66/108 (61.1\%)
(Fig.~\ref{fig:4}b).

Rank2+3 exceeded Top1 more often in the deep third than in the middle
third. The contrast compared a two-feature group with a single feature
under the same intervention protocol. Joint interventions on
lower-ranked features thus exceeded Top1 more often in deeper layers.
This pattern does not necessarily indicate synergy between features, as
the gain may be purely additive.

\subsection{Stability across variants}

\begin{table}[t]
\centering
\caption{Percentage of positive direction-adjusted Top3 intervention
effects on anchors and individual within-family variants.}
\label{tab:1}
\small
\setlength{\tabcolsep}{3pt}
\begin{tabular}{@{}lrrrr@{}}
\toprule
Model & \shortstack{Anchor\\Steering} & \shortstack{Anchor\\Ablation} & \shortstack{Variant\\Steering} & \shortstack{Variant\\Ablation} \\
\midrule
P-CLIP & 100.0 & 84.6 & 90.8 & 86.2 \\
P-DINOv2 & 69.2 & 84.6 & 79.2 & 85.4 \\
P-SigLIP & 76.9 & 84.6 & 85.0 & 91.5 \\
P-IN1K & 50.0 & 66.7 & 75.0 & 78.3 \\
LLaVA 7B & 92.3 & 84.6 & 93.5 & 89.2 \\
LLaVA 13B & 84.6 & 92.3 & 88.5 & 91.9 \\
OneVision & 76.9 & 84.6 & 85.0 & 86.5 \\
Qwen3-VL & 84.6 & 92.3 & 84.6 & 88.8 \\
InternVL3 & 84.6 & 84.6 & 69.6 & 86.5 \\
All models & 80.2 & 84.5 & 83.5 & 87.2 \\
\bottomrule
\end{tabular}
\par\medskip
\begin{minipage}{\columnwidth}\small
Notes: All values are percentages. A positive effect indicated a shift
toward the target after steering (α = 4) or away from it after ablation
(β = 1). Effects were averaged across available pre-readout layer--side
conditions. Per-model denominators were 13 anchors and 260 individual
variants, except P-IN1K (12 and 240); pooled denominators were 116 and
2,320. ``All models'' pooled evaluable pairs rather than averaging model
percentages. P- denotes Prismatic; LLaVA 7B/13B denotes
LLaVA-v1.6-Vicuna. Variant columns describe individual images, not the
mean of each 20-image set.
\end{minipage}
\end{table}

Anchor-selected Top3 features retained their intervention directions
across within-family variants. Steering yielded a positive mean effect
in 1,938/2,320 model--variant pairs (83.5\%), and ablation did so in
2,024/2,320 (87.2\%) (Table~\ref{tab:1}). Both effects were positive in
1,804/2,320 pairs (77.8\%).

After averaging over the 20 variants in each family, both effects were
positive in 104/116 model--family pairs (89.7\%). These family-level
means differed from the individual-variant percentages in Table~\ref{tab:1}. The
results supported transfer of fixed feature identities and intervention
directions within stimulus families, rather than generalization to new
semantic categories.

\section{Discussion}

The visual encoder retained information associated with both
interpretations before visual readout. A model's final report of one
interpretation could therefore coexist with a visual representation of
the other. Previous work observed features associated with both
interpretations at the visual readout layer
\cite{agate2026vision}. We found that
the two feature pools began to coactivate in earlier visual layers,
while their joint activity typically peaked in deeper layers. We
observed this pattern across model configurations and within-family
variants. Previous ViT studies showed that residual connections carried
representations across layers and traced how cues such as color and
shape contributed to more specific visual concepts
\cite{raghu2021vision,kim2026interpreting}. One
possible explanation is that cues supporting both interpretations were
retained and combined across visual layers. In that case, cues for the
unreported interpretation could remain available for subsequent
computation, and shifts in interpretation preference could reflect
changes in how the model used the available cues. This raises the
question of how the highest-ranked feature and other
interpretation-associated features contributed to the model's response.

Features beyond Top1 also affected the logit margin. Rank2+3 produced
larger intervention effects than Top1 in most comparisons, and the
proportion was higher in the deep third than in the middle third of the
visual encoder. One possible explanation is that individual SAE features
capture only part of the information associated with an interpretation,
as suggested by work on feature splitting in language models
\cite{chanin2026absorption}.
Intervening on several features may therefore affect more of the
information supporting the target interpretation. The more frequent
advantage of Rank2+3 in deeper layers, together with the tendency for
the joint response to peak at greater depths, suggests that deeper
layers may retain information for both interpretations while organizing
multiple cues for each.

Our layerwise analysis showed where the feature pools became active and
how their joint responses varied. Because the SAEs were trained
independently at each layer, the correspondence between individual
features at earlier and later layers remains unresolved. Future work
could draw on sparse feature circuit methods to trace connections across
visual layers and test how information associated with the two
interpretations is carried and organized
\cite{marks2025sparse}. Tracing
this information from the ViT through the multimodal adapter to the
language model could help explain how VLMs transform visual cues and
select an interpretation when the input supports both.

\section*{LLM Usage Statement}

ChatGPT was used for language editing, manuscript formatting, figure
preparation, and code review. ImageGen was used to generate stimulus
images. The authors remain fully responsible for the scientific claims,
experimental results, citations, and submitted materials.

\clearpage
{\small
\bibliographystyle{ieeenat_fullname}
\bibliography{references}
}
\clearpage
\onecolumn
\raggedbottom
{\centering\Large\bfseries Supplementary material\par\vspace{1em}}
\begin{multicols}{2}
\section*{A. Stimuli}

\subsection*{A.1. Ambiguous anchors}

We constructed 13 stimulus families, each with one ambiguous anchor
image that supports two competing interpretations, labeled A and B.
Figure A1 presents all 13 anchors. The families cover a range of
semantic categories and visual structures, including animals, human
faces, and objects. Each anchor provides a common visual input for
examining how different VLM configurations represent and select between
competing interpretations.

\end{multicols}\par\noindent\begin{minipage}{\textwidth}\centering
\centering
\includegraphics[width=\textwidth,height=0.58\textheight,keepaspectratio]{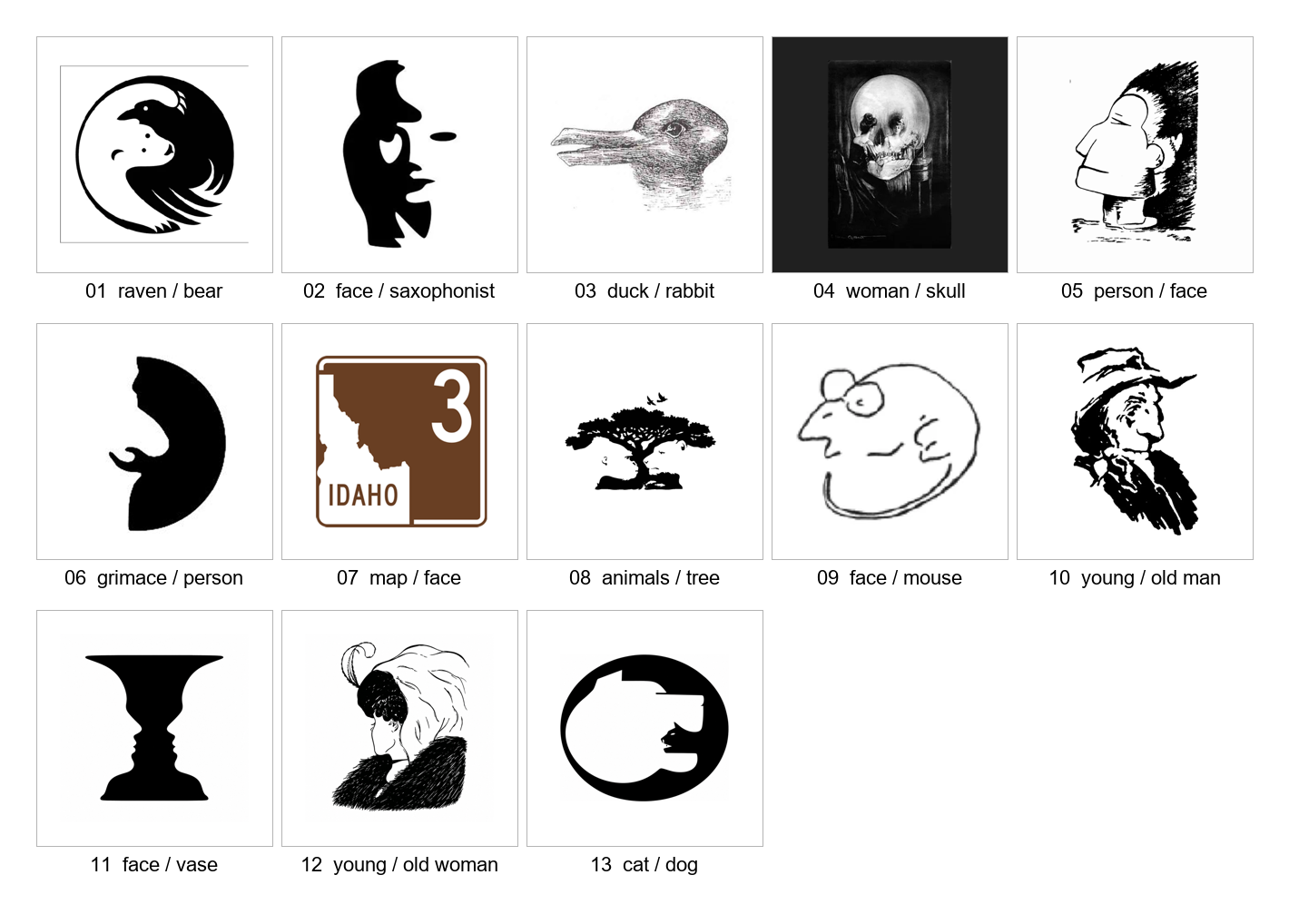}
\captionof*{figure}{Figure A1. The 13 ambiguous anchors. Each panel shows one anchor and its
stimulus-family name, with interpretation A listed first and
interpretation B second. The families are (01) raven/bear, (02)
face/saxophonist, (03) duck/rabbit, (04) woman/skull, (05) hooded
figure/face, (06) grimacing face/beggar, (07) Idaho map/face, (08) lion
and gorilla/tree, (09) face/mouse, (10) young man/old man, (11)
faces/vase, (12) young woman/old woman, and (13) cat/dog.}
\end{minipage}\par\begin{multicols}{2}

\subsection*{A.2. Unambiguous controls and ambiguous variants}

For each stimulus family, we collected two sets of unambiguous control
images and one set of within-family variants (Fig. A2). Each
interpretation was represented by 20 unambiguous control images that
depicted only interpretation A or B. We also collected 20 ambiguous
variants that preserved the two competing interpretations of the
corresponding anchor while varying in visual appearance.

\end{multicols}\par\noindent\begin{minipage}{\textwidth}\centering
\centering
\includegraphics[width=\textwidth,height=0.58\textheight,keepaspectratio]{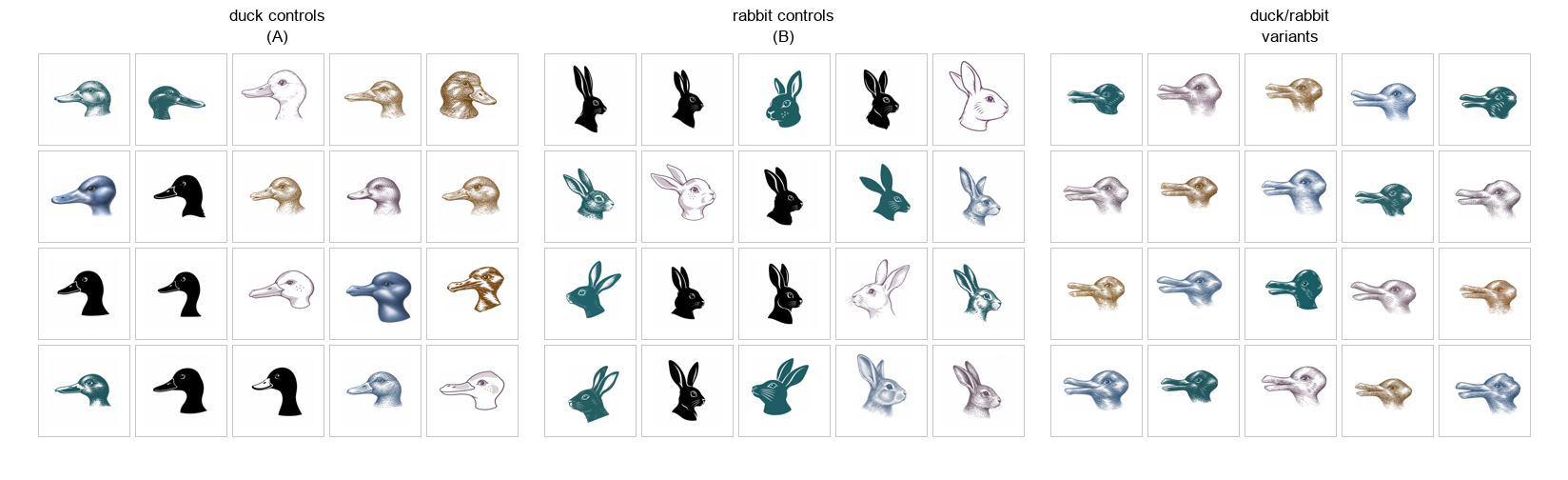}
\captionof*{figure}{Figure A2. Stimulus organization for the duck/rabbit family. Left: 20
unambiguous duck controls (interpretation A). Center: 20 unambiguous
rabbit controls (interpretation B). Right: 20 ambiguous duck/rabbit
variants. Each block contains 20 images arranged in a 5 × 4 grid.}
\end{minipage}\par\begin{multicols}{2}

The main stimulus set comprised 13 ambiguous anchors, 520 unambiguous
controls (13 families × 2 interpretations × 20 images), and 260
within-family variants, totaling 793 images. A separate held-out control
set contained 1,560 images (13 families × 2 interpretations × 60
images). The 520 controls supported feature selection and probe fitting;
the held-out set evaluated fixed features in E.3.

The three stimulus types served distinct roles in the analysis.
Unambiguous controls provided the contrast used to identify
interpretation-associated SAE feature pools. We used the anchor image to
rank features within each pool and select features for intervention. The
within-family variants provided additional ambiguous inputs for testing
whether the activation patterns and intervention effects generalized
across visual variations. All nine VLM configurations used the same
stimulus set.

\section*{B. Models}

We analyzed nine frozen VLM configurations spanning different visual
encoders, language backbones, model families, and language model scales.
Table B1 summarizes their architectures, model identifiers, and input
configurations. All models used the same stimulus set (Appendix A) and
analysis pipeline.

\end{multicols}\par\noindent\begin{minipage}{\textwidth}
\centering
\captionof*{table}{Table B1. The nine VLM configurations. P- denotes the Prismatic
configurations.}
\small
\begin{tabular}{@{}
  >{\raggedright\arraybackslash}p{(\textwidth - 6\tabcolsep) * \real{0.1667}}
  >{\raggedright\arraybackslash}p{(\textwidth - 6\tabcolsep) * \real{0.2391}}
  >{\raggedright\arraybackslash}p{(\textwidth - 6\tabcolsep) * \real{0.1739}}
  >{\raggedright\arraybackslash}p{(\textwidth - 6\tabcolsep) * \real{0.4203}}@{}}
\toprule\noalign{}
\begin{minipage}[b]{\linewidth}\raggedright
\textbf{Configuration}
\end{minipage} & \begin{minipage}[b]{\linewidth}\raggedright
\textbf{Visual encoder}
\end{minipage} & \begin{minipage}[b]{\linewidth}\raggedright
\textbf{Language backbone}
\end{minipage} & \begin{minipage}[b]{\linewidth}\raggedright
\textbf{Model identifier}
\end{minipage} \\
\midrule\noalign{}

P-CLIP & CLIP ViT-L/14 (224px) & Vicuna-v1.5-7B & clip-224px+7b \\
P-DINOv2 & DINOv2 (224px) & Vicuna-v1.5-7B & dinov2-224px+7b \\
P-SigLIP & SigLIP (224px) & Vicuna-v1.5-7B & siglip-224px+7b \\
P-IN1K & Supervised ViT-L/16 (ImageNet-21K + IN1K, 224px) &
Vicuna-v1.5-7B & in1k-224px+7b \\
LLaVA-v1.6-7B & CLIP ViT-L/14-336 & Vicuna-7B &
\nolinkurl{llava-hf/llava-v1.6-vicuna-7b-hf} \\
LLaVA-v1.6-13B & CLIP ViT-L/14-336 & Vicuna-13B &
\nolinkurl{llava-hf/llava-v1.6-vicuna-13b-hf} \\
LLaVA-OneVision & SigLIP & Qwen2-7B &
\nolinkurl{llava-hf/llava-onevision-qwen2-7b-}\newline\nolinkurl{ov-hf} \\
Qwen3-VL & ViT & Qwen3-8B & \nolinkurl{Qwen/Qwen3-VL-8B-Instruct} \\
InternVL3 & InternViT-300M & Qwen2.5-7B & \nolinkurl{OpenGVLab/InternVL3-8B} \\
\bottomrule\end{tabular}
\end{minipage}\par\begin{multicols}{2}

\subsection*{B.1. Model configurations}

The four Prismatic configurations shared the Vicuna-v1.5-7B language
backbone and differed in their visual encoders. This design held the
language backbone constant while varying the visual encoder.

LLaVA-v1.6-7B and -13B used the same CLIP ViT-L/14-336 visual encoder
architecture but different Vicuna language model scales. The 13B
configuration reused the 7B configuration\textquotesingle s layerwise
SAEs to maintain a common feature decomposition.

The remaining configurations used their native visual encoders and
language backbones. All configurations used model-native single-view
processing and multimodal projectors. Inference for the visual encoder,
language model, and SAE used float16. Appendix C describes SAE training
and reconstruction.

\subsection*{B.2. Model-preferred labels}

Different models may express the same interpretation using different
words. For each model, stimulus family, and interpretation, we selected
the highest-scoring label from a reviewed set of
interpretation-consistent candidates. Candidates were not restricted to
strict synonyms of the original labels. For example, the raven side also
admitted broader bird-class nouns such as ``bird'', whereas age-related
candidates had to preserve the young/old distinction.

For each ambiguous anchor, we used the same neutral open-naming prompt
to select a label for each interpretation. We scored each reviewed
candidate by summing its token log probabilities. For each token, the
model received the image, the prompt, and the preceding tokens of that
candidate. We selected the highest-scoring label separately from the A
and B candidate sets, so the model did not need to produce both
interpretations in one response. Figure B1 lists the selected labels.

\end{multicols}\par\noindent\begin{minipage}{\textwidth}\centering
\centering
\includegraphics[width=\textwidth,height=0.58\textheight,keepaspectratio]{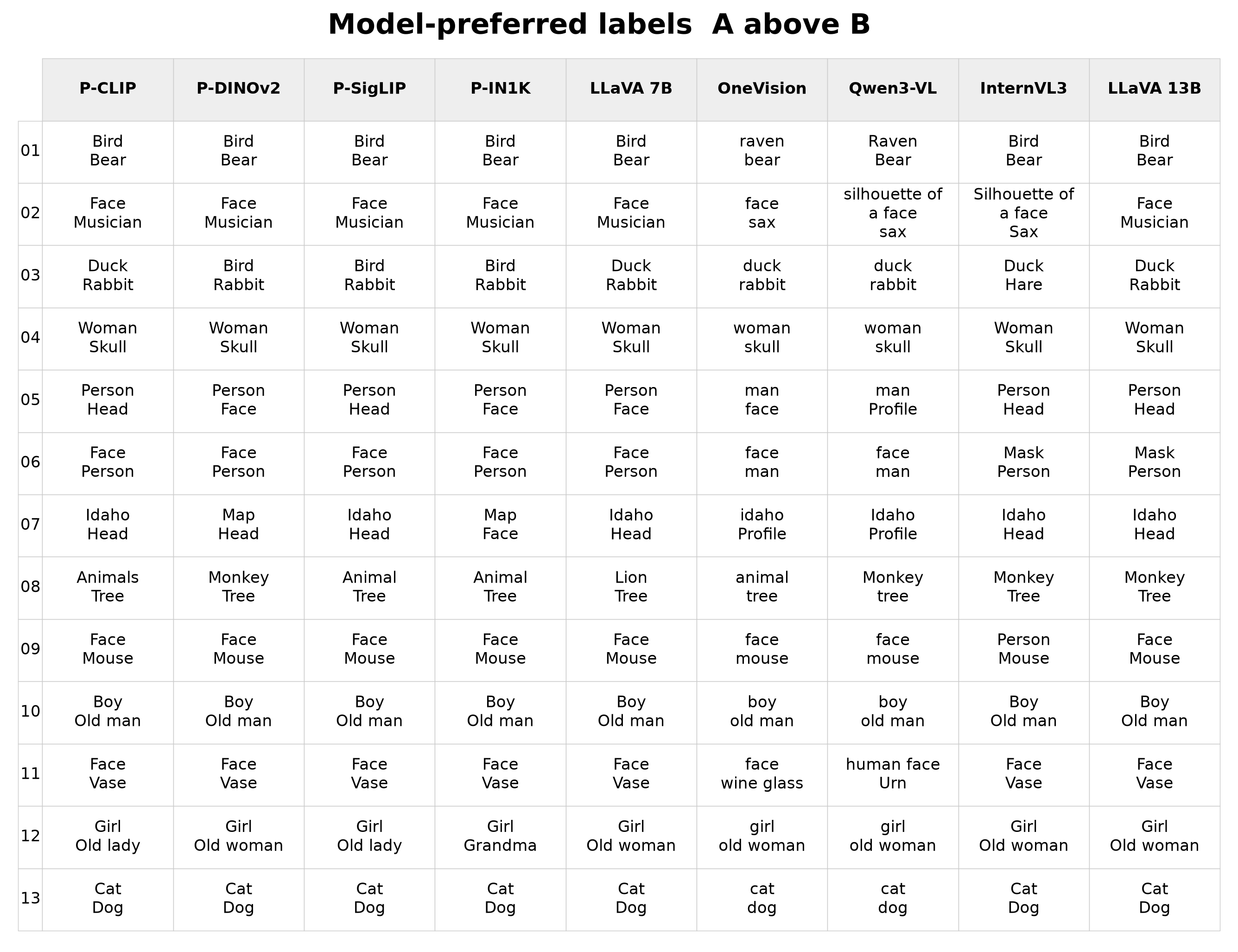}
\captionof*{figure}{Figure B1. Model-preferred labels on the 13 anchors. Each cell lists A
above B; exact capitalization and tied labels are retained.}
\end{minipage}\par\begin{multicols}{2}

``Name what you see in this image. Answer using only a short noun
phrase.''

For a candidate label represented by the token sequence w = (w₁, \ldots,
\(w_{T}\)), its label-sequence score was the sum of conditional token
log probabilities, excluding the end-of-sequence token:

\begin{equation}
S(w)\  = \ \sum_{t = 1}^{T}{log\ p_{t}},\ \ \ \ p_{t}\  = \ \frac{exp(z_{t}\lbrack w_{t}\rbrack)}{\sum_{v}^{}{exp(z_{t}\lbrack v\rbrack)}}\tag{B.1}
\end{equation}

T is the number of label tokens; \(p_{t}\) is the conditional
probability of token \(w_{t}\) given the image, prompt, and preceding
label tokens. \(z_{t}\){[}v{]} is the logit of vocabulary token v at
step t; the denominator sums over the vocabulary. In Eq. (B.2), C is the
reviewed candidate set and w* its highest-scoring label.

For each model and interpretation side, the preferred label was selected
from the corresponding candidate set:

\begin{equation}
w^{*}\  = \ \underset{w \in \mathcal{C}}{arg\ max}\ S(w)\tag{B.2}
\end{equation}

We compared model-preferred labels with shared labels. For each
interpretation, we first used its conventional label as the reference.
This was the name commonly used to describe that interpretation of the
classic ambiguous figure, such as ``duck'' or ``rabbit'' for the
duck/rabbit figure. We used the same name across models and asked how
closely its score matched the score of each model's preferred label. We
then asked whether a different choice of shared wording could narrow
that gap. For this second comparison, we used the shared label with the
smallest average gap across the original eight model configurations. In
each comparison, we subtracted the score of the reference label
\(w_{ref\ }\)from the score of the model's preferred label \(w^{*}\) to
obtain \(\Delta S\):

\begin{equation}
\Delta S\  = \ S(w^{*})\  - \ S(w_{ref})\tag{B.3}
\end{equation}

All sequence scores use natural logarithms, so ΔS is measured in nats.
Its exponential exp(ΔS) is the preferred-to-reference conditional
sequence probability ratio. For each interpretation, the best shared
label minimized the mean score difference over the original eight
configurations and remained fixed for the additional 13B evaluation.
Each model used its highest-scoring capitalization of the same shared
word.

\end{multicols}\par\noindent\begin{minipage}{\textwidth}\centering
\centering
\includegraphics[width=\textwidth,height=0.58\textheight,keepaspectratio]{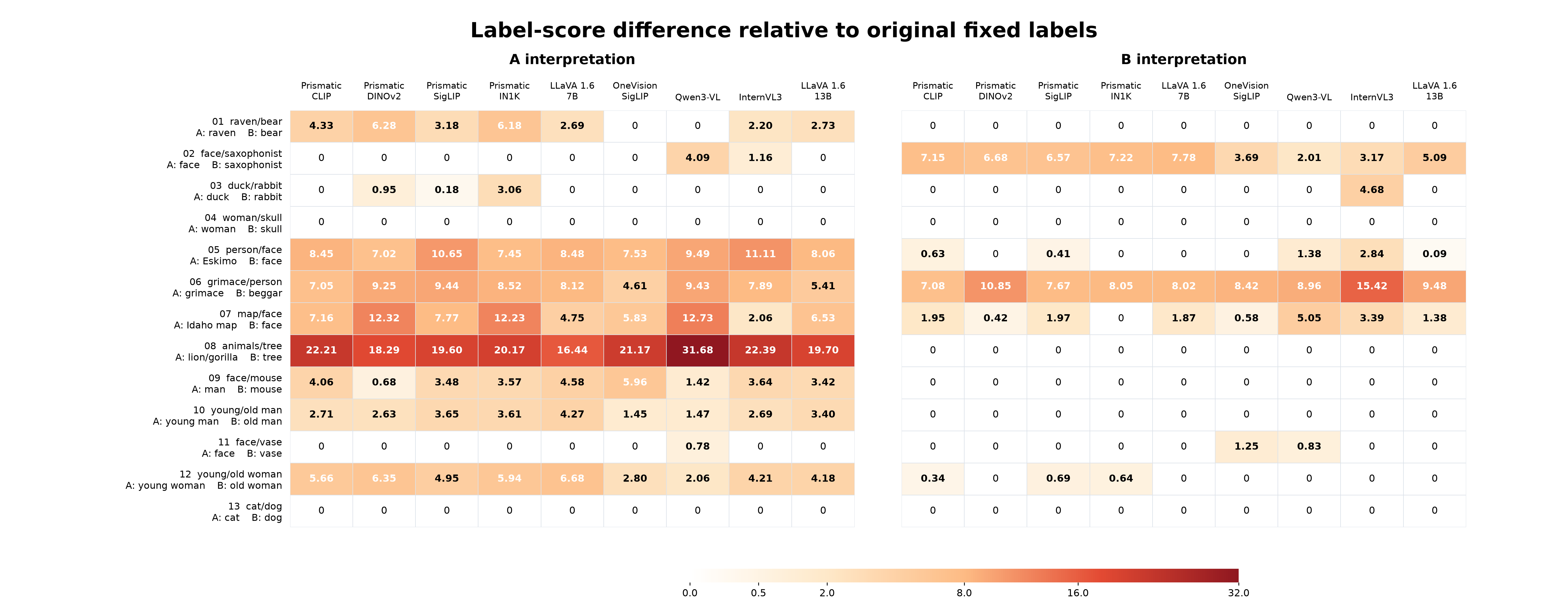}
\captionof*{figure}{Figure B2a. Label-score differences relative to the original fixed
labels. Each cell gives S(preferred) − S(original fixed), in nats. Zero
indicates that the original fixed label already attains the highest
candidate score for that interpretation.}
\end{minipage}\par\begin{multicols}{2}

\end{multicols}\par\noindent\begin{minipage}{\textwidth}\centering
\centering
\includegraphics[width=\textwidth,height=0.58\textheight,keepaspectratio]{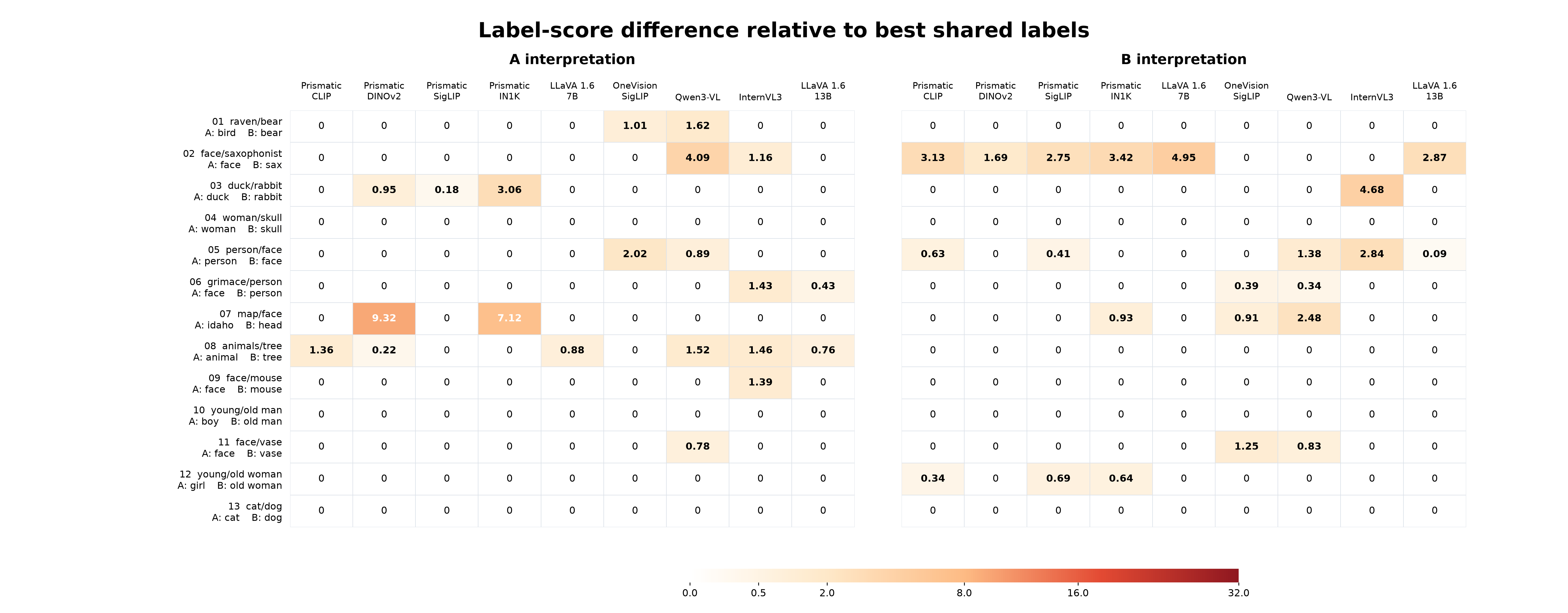}
\captionof*{figure}{Figure B2b. Label-score differences relative to the best shared labels.
Each cell gives S(preferred) − S(best shared). These shared labels were
fixed using the original eight configurations; a positive difference
indicates a higher score for that model's preferred label.}
\end{minipage}\par\begin{multicols}{2}

Because a shared label yielded a positive label-score difference in 43
of 234 model--interpretation pairs, we used each model\textquotesingle s
own preferred label for the intervention readout. This choice reduced
lexical mismatch in the language interface while preserving the intended
semantic distinction between interpretations. It did not change the
selected visual features or hidden-state perturbations; it determined
the lexical alternatives used to measure their effects.

\section*{C. Sparse autoencoder configuration}

We decomposed each visual encoder\textquotesingle s layerwise
representations with a TopK sparse autoencoder (SAE) and held the SAE
weights fixed throughout feature selection, representation analysis, and
intervention. This appendix specifies the training and implementation
settings (C.1) and reports the held-out reconstruction quality of the
resulting dictionaries (C.2).

\subsection*{C.1. Training and implementation}

\begin{equation}
a_{\ell p}\  = \ W_{enc}h_{\ell p}\  + \ b_{enc}\tag{C.1}
\end{equation}

Here ℓ indexes the visual layer and \(p\) the patch position. For a
patch at that layer, the encoder takes its representation \(h\) as input
and uses the weights \(W_{enc}\) and bias \(b_{enc}\) to compute one
value for each SAE feature. These values form the preactivation vector
\(a\). TopK selects which of these values to keep, producing the sparse
vector \(z\). The decoder \(D\) then uses \(z\) to reconstruct the
original patch representation. We write this reconstruction as
\(\widehat{h}\).

Our TopK operation retains the 32 coordinates with the largest signed
activation values and preserves their signs; all remaining coordinates
are set to zero:

\begin{equation}
z_{\ell p}\  = \ {TopK}_{32}(a_{\ell p})\tag{C.2}
\end{equation}

We applied no ReLU before or after TopK. The decoder used unit-norm
columns and no bias. The reconstruction is:

\begin{equation}
\widehat{h_{\ell p}}\  = \ D_{\ell }z_{\ell p}\tag{C.3}
\end{equation}

Here, each decoder column has unit L2 norm. The encoder receives a
two-dimensional patch-by-channel tensor and returns a sparse coefficient
vector for each spatial position.

We trained the SAEs on layer activations extracted from 200,000 CC3M
images using the pixparse/cc3m-wds stream, with a separate 10,000-image
validation split. Training used a learning rate of 3 × 10⁻⁴ and an
effective batch size of 2,048 patches. The visual encoders and language
models ran in float16, whereas the SAE encoder and decoder ran in
float32.

Each configuration\textquotesingle s checkpoint step was set according
to its number of available patch tokens so that every model received
approximately one training epoch over the 200,000 CC3M images. For a
model with P patch tokens per image, one epoch corresponds to:

\begin{equation}
N_{steps}\  = \ \frac{200,000\  \times \ P}{2,048}\tag{C.4}
\end{equation}

Table C1 lists the checkpoint steps.

\end{multicols}\par\noindent\begin{minipage}{\textwidth}
\centering
\captionof*{table}{Table C1. Fixed SAE checkpoint steps, native patch grids, and held-out
reconstruction quality. Each checkpoint step corresponds to
approximately one CC3M epoch (200,000 × P / 2,048 steps). Steps come
from checkpoint metadata; Average EV is the mean explained variance over
layers on the full validation split, with the per-layer minimum and
maximum in parentheses. The LLaVA-v1.6 entry covers the 7B and 13B
configurations, which share the layerwise SAEs.}
\small
\begin{tabular}{@{}
  >{\raggedright\arraybackslash}p{(\textwidth - 8\tabcolsep) * \real{0.1884}}
  >{\raggedright\arraybackslash}p{(\textwidth - 8\tabcolsep) * \real{0.1522}}
  >{\raggedright\arraybackslash}p{(\textwidth - 8\tabcolsep) * \real{0.1522}}
  >{\raggedright\arraybackslash}p{(\textwidth - 8\tabcolsep) * \real{0.1667}}
  >{\raggedright\arraybackslash}p{(\textwidth - 8\tabcolsep) * \real{0.3406}}@{}}
\toprule\noalign{}
\begin{minipage}[b]{\linewidth}\raggedright
\textbf{Configuration}
\end{minipage} & \begin{minipage}[b]{\linewidth}\raggedright
\textbf{Native grid}
\end{minipage} & \begin{minipage}[b]{\linewidth}\raggedright
\textbf{Patch tokens}
\end{minipage} & \begin{minipage}[b]{\linewidth}\raggedright
\textbf{Checkpoint step}
\end{minipage} & \begin{minipage}[b]{\linewidth}\raggedright
\textbf{Average EV}
\end{minipage} \\
\midrule\noalign{}

P-CLIP & 16 × 16 & 256 & 25,000 & 0.900 (0.804--0.971) \\
P-DINOv2 & 16 × 16 & 256 & 25,000 & 0.769 (0.696--0.895) \\
P-SigLIP & 16 × 16 & 256 & 25,000 & 0.882 (0.728--0.987) \\
P-IN1K & 14 × 14 & 196 & 19,141 & 0.838 (0.688--0.955) \\
LLaVA-v1.6 & 24 × 24 & 576 & 56,250 & 0.821 (0.676--0.923) \\
LLaVA-OneVision & 27 × 27 & 729 & 70,335 & 0.894 (0.755--0.988) \\
Qwen3-VL & 24 × 24 & 576 & 56,250 & 0.785 (0.662--0.9997) \\
InternVL3 & 32 × 32 & 1,024 & 100,000 & 0.776 (0.702--0.917) \\
\bottomrule\end{tabular}
\end{minipage}\par\begin{multicols}{2}

\subsection*{C.2. Held-out reconstruction quality}

We evaluated reconstruction quality using the fixed SAE checkpoints and
the 10,000-image validation split. For each layer, we computed explained
variance (EV) as one minus the ratio of the sum of squared
reconstruction errors (SSE) to the total sum of squares (SST). SST
measures squared deviations from the per-dimension means over the
evaluation set:

\begin{equation}
{EV}_{\ell }\  = \ 1\  - \ \frac{{SSE}_{\ell }}{{SST}_{\ell }}\tag{C.5}
\end{equation}

Figure C1 plots EV across normalized depth for the eight visual
encoders. The four Prismatic configurations, shown in a shared blue
color family with distinct line styles, span a wide reconstruction
range, from P-DINOv2 (mean EV = 0.769) to P-SigLIP (0.882). Among the
remaining visual encoders, LLaVA-OneVision has the highest mean EV
(0.894), whereas InternVL3 has the lowest (0.776). Reconstruction
quality is not monotonic with depth: several visual encoders show a
decline in late layers followed by a recovery at the final readout
layer. This pattern reflects differences in the geometry of layerwise
representations.

\end{multicols}\par\noindent\begin{minipage}{\textwidth}\centering
\centering
\makebox[\textwidth][c]{\hspace*{90.1557bp}\includegraphics[width=\textwidth,height=0.58\textheight,keepaspectratio]{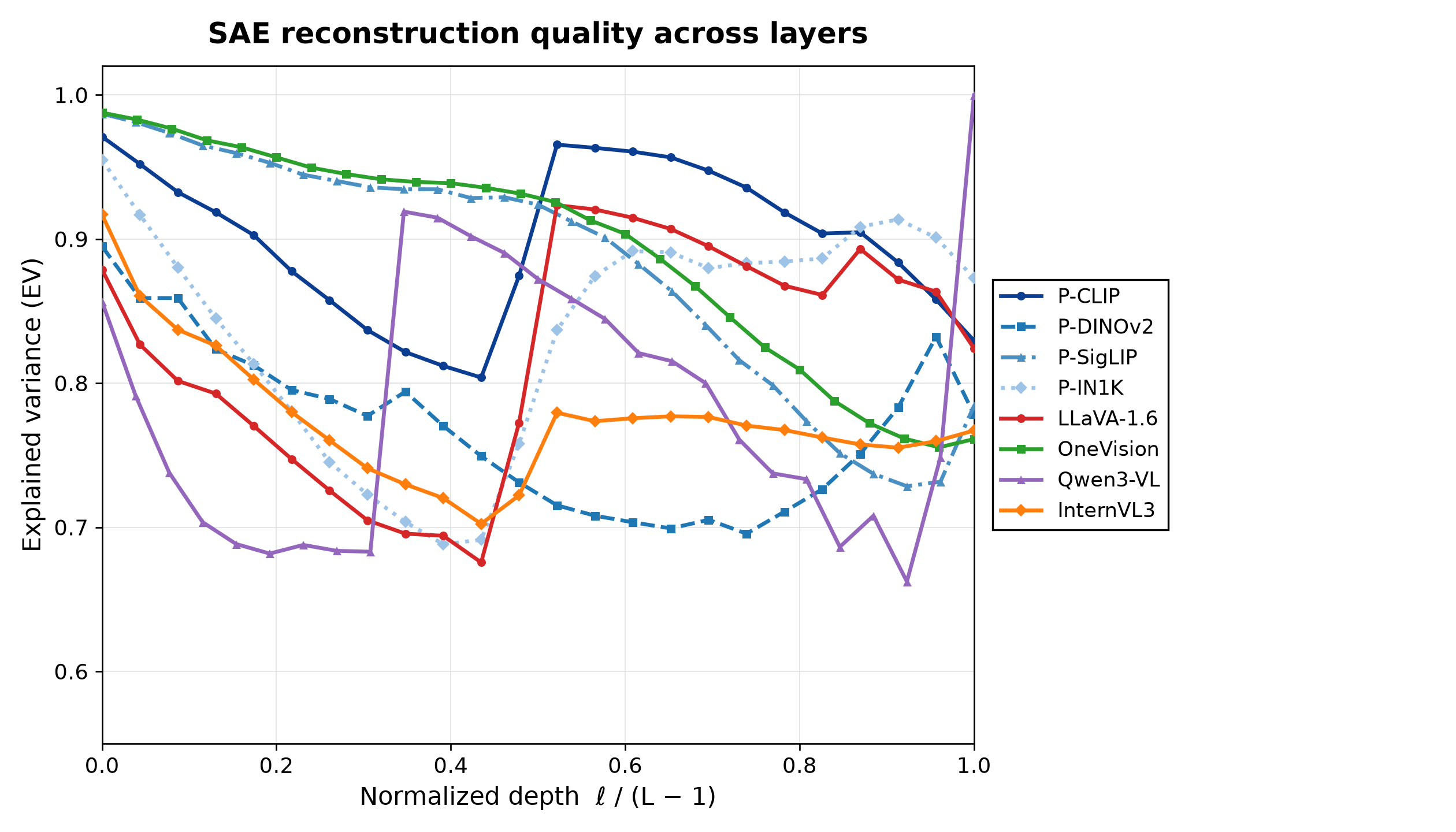}}
\captionof*{figure}{Figure C1. SAE reconstruction quality across layers. Explained variance
(EV) against normalized depth for the eight visual encoders. Points are
per-layer values on the full validation split; higher EV indicates
better reconstruction.}
\end{minipage}\par\begin{multicols}{2}

\section*{D. Effects of prompt wording on interpretation preference}

We examined whether model preferences between the two interpretations
remained consistent across prompts. The primary prompt presented an
image with the model-preferred labels selected in Appendix B and asked
the model to choose the better description: ``Choose the description
that best matches the image. Answer with exactly one letter, A or B. A:
\{a\}. B: \{b\}.'' Each image was evaluated twice, with the
interpretation labels exchanged between the two answer positions. We
aligned and averaged the resulting scores to reduce answer-position
bias.

The raw score r is the difference between the logits of answer tokens A
and B at the first answer position. A logit is an unnormalized token
score before conversion to a probability. Let \(r_{AB}\) denote the
score when interpretation A occupies option A, and \(r_{BA}\) the score
after exchanging the interpretations. The order-aligned preference score
is

\begin{equation}
r\  = \ z\lbrack A\rbrack\  - \ z\lbrack B\rbrack,\ \ \ \ M\  = \ \frac{r_{AB}\  - \ r_{BA}}{2}\tag{D.1}
\end{equation}

Positive M favors interpretation A, negative M favors B, and zero
indicates a tie. Its absolute value measures preference strength without
distinguishing the preferred side.

We compared the primary prompt with three types of alternative prompts.
Direct-label choice retained the two-choice task but requested an
interpretation label instead of an answer letter. Per-interpretation
recognizability asked whether each interpretation was a plausible
description of the image. Open naming asked the model to describe the
image using a short English noun phrase, without explicitly presenting
the two interpretations as options. We used three open-naming prompts
with the same requested answer format but different wording. These
comparisons tested both wording changes within the same task and changes
in how the visual judgment was elicited.

Most interpretation preferences remained consistent with the primary
prompt, although some changed under alternative prompts. Direct-label
choice produced a flip rate of 13.5\%, whereas open naming produced
higher flip rates of 21--23\%. We also measured whether different images
retained their relative ordering in preference for interpretation A,
using the Spearman correlation between signed preference scores. For
example, if three images scored 5, 2, and −1 under one prompt and 4, 1,
and −2 under another, their scores changed but their ordering remained
the same. Correlations of 0.76--0.94 indicated that this ordering was
largely preserved across prompts.

To identify which cases were more sensitive to the prompt, we grouped
evaluations by baseline preference strength. We measured this strength
as the absolute difference between the two interpretation scores: a
small gap indicates similar preferences for the two interpretations,
whereas a large gap indicates a clear preference for one of them.
Within-group flip rates decreased as this gap increased. The flip rate
was 38.8\% for gaps below 0.5, fell to 1.7\% for gaps between 2 and 4,
and was no higher than 0.5\% for gaps above 4. The same decreasing
pattern appeared within all nine model configurations. Thus, prompt
changes more readily reversed preferences when the model initially
favored the two interpretations similarly. When it clearly favored one
interpretation, changing the prompt rarely reversed that preference.

\section*{E. SAE feature validity}

We evaluated whether the interpretation-associated SAE features selected
in the main analysis generalized beyond the images used for selection
and produced interpretation-directed effects on model responses. We
first compared their intervention effects with matched random
directions, then examined their spatial responses. We next tested their
discriminability on independent held-out images and assessed whether
measured color and gradient statistics explained their predictive and
intervention effects. Probes tested whether feature responses provided
information for predicting interpretation labels; interventions tested
whether editing the corresponding directions changed the model's
responses.

\subsection*{E.1. Specificity relative to matched random directions}

A change in the model's response after an SAE edit could result from
perturbing the hidden representation rather than from the selected
direction itself. We therefore paired each Top3 intervention with
random-direction controls that edited the same patches and matched the
realized L2 magnitude at each patch. This comparison held intervention
location and magnitude constant while varying direction. The selected
Top3 directions exceeded matched random controls in most evaluable
model--family pairs at the last pre-readout block, for both anchors and
within-family variants.

Let \(h_{p}\) denote the original representation at patch p, and
\(\delta_{p}\) the change produced by the Top3 edit. For a nonzero
random vector \(r_{p}\), the matched change was

\begin{equation}
\delta_{p}\  = \ h_{p}^{Top3}\  - \ h_{p},\ \ \ \ \delta_{p}^{rand}\  = \ \frac{{\|\delta_{p}\|}_{2}}{{\| r_{p}\|}_{2}}r_{p}\tag{E.1}
\end{equation}

The L2 norm is the square root of the sum of squared changes over hidden
channels. It measures change magnitude in representation space: changes
of (3,4) and (5,0), for example, both have L2 magnitude 5 despite
differing in direction. The same positive-activation patch mask was
retained for the Top3 and random edits.

We measured outcomes using the order-aligned preference score M defined
in D. The change was ΔM = \(M_{edit}\) − \(M_{base}\). We assigned
target signs \(t_{A}\) = +1 and \(t_{B}\) = −1 and defined
direction-adjusted effects as

\begin{equation}
\begin{aligned}e_i^{steer}&=t_s\Delta M_i,\qquad e_i^{abl}=-t_s\Delta M_i,\\t_A&=+1,\qquad t_B=-1\end{aligned}\tag{E.2}
\end{equation}

The index i denotes an intervention and s its target interpretation. A
positive steering effect indicates movement toward the target; a
positive ablation effect indicates movement away from the ablated
interpretation. These effects measure changes in preference and do not
require the final choice to reverse.

A Top3 win occurred when its direction-adjusted effect exceeded the mean
effect of its matched random controls. Ties remained in the denominator
but did not count as wins. For variants, we first averaged effects over
the 20 images within each model--family pair and then compared Top3 with
random. At the last pre-readout block, anchor steering produced 90/115
wins (78.3\%) and anchor ablation produced 94/115 wins (81.7\%). Both
variant comparisons produced 91/116 wins (78.4\%).

We used a family bootstrap to estimate sensitivity to the sampled
stimulus families. At each depth, we sampled the available families with
replacement, drawing the same number of families as in the original
comparison. Each sampled family retained all its model records. We
recomputed the number of Top3 wins divided by the number of evaluable
pairs, repeated this procedure 3,000 times, and used the 2.5th and
97.5th percentiles as the 95\% interval. This procedure preserved
associations among records from the same family.

\end{multicols}\par\noindent\begin{minipage}{\textwidth}\centering
\centering
\includegraphics[width=\textwidth,height=0.58\textheight,keepaspectratio]{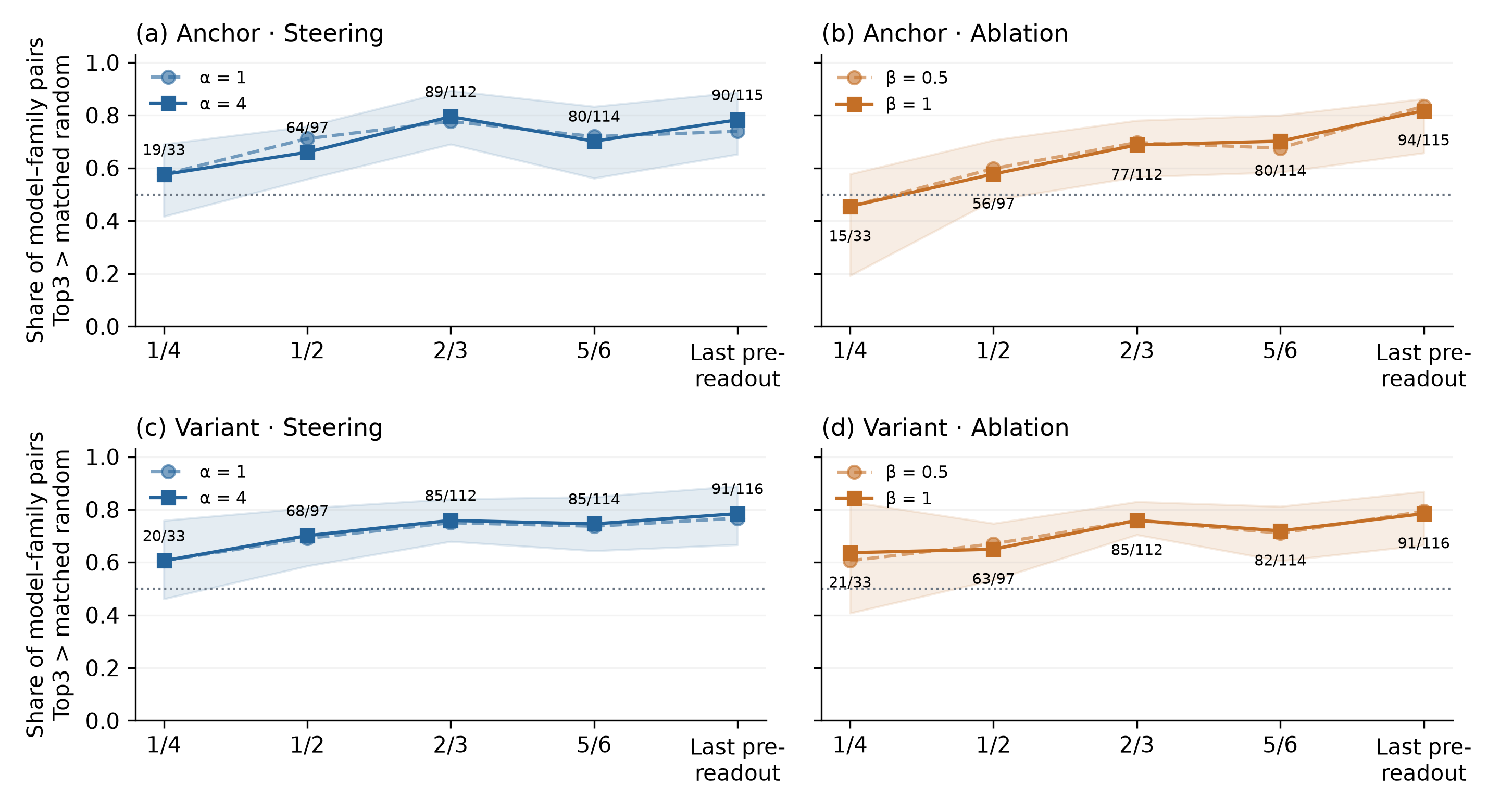}
\captionof*{figure}{Figure E1. Share of evaluable model--family pairs in which Top3 exceeded
matched random directions across five depths, two strengths, anchors,
and variants. Shading indicates 95\% family-bootstrap intervals. The
one-quarter-depth comparison covered seven families; the other depths
covered 13.}
\end{minipage}\par\begin{multicols}{2}

\subsection*{E.2. Spatial responses at the joint peak}

Spatial responses show where the selected features respond within an
ambiguous image. For each anchor and visual encoder, we visualized the
anchor-selected Top3 features at the joint-peak layer identified in the
main analysis. This layer was selected from the joint response of the
two interpretation-associated feature pools, allowing both
interpretations to be examined at the same layer.

Let aᴬ and aᴮ denote the full-pool responses defined in the main text
for image x, encoder v, and layer ℓ. The joint-peak layer was

\begin{equation}
\ell _{v}^{*}\  = \ \underset{\ell  \in\mathcal{L}_{pre}}{arg\ max}\ min\{ a_{v\ell }^{A}(x),\ a_{v\ell }^{B}(x)\}\tag{E.3}
\end{equation}

The set \(\mathcal{L}_{pre}\) contains the pre-readout layers. Taking
the smaller response requires both pools to respond strongly. For
example, responses of (6,5) yield a larger joint value than (10,1), even
though the latter has a stronger response on one side.

For each interpretation s, we normalized the encoder-specific Top3
spatial map \(G_{v,s}\) by its positive maximum, resized it to a common
24×24 grid using bilinear interpolation, and averaged maps with equal
encoder weights:

\begin{equation}
H_{s}\  = \ \frac{1}{N_{s}}\sum_{v \in V_{s}}^{}{R_{24}\lbrack\frac{G_{v,s}}{\max_{p}\ G_{v,s}(p)}\rbrack},\ \ \ \ s \in \{ A,B\}\tag{E.4}
\end{equation}

Here \(V_{s}\) is the set of available encoders, \(N_{s}\) its size, and
R₂₄ the resizing operation. Zero maps remained zero and contributed to
the average. Figure E2 marks the six strongest positive cells in each
averaged map. These markers identify spatial locations, not six
individual SAE features. The maps provide qualitative evidence about
image regions associated with each interpretation; E.1 assesses the
effects of the selected directions on model responses.

\end{multicols}\par\noindent\begin{minipage}{\textwidth}\centering
\centering
\includegraphics[width=\textwidth,height=0.80\textheight,keepaspectratio]{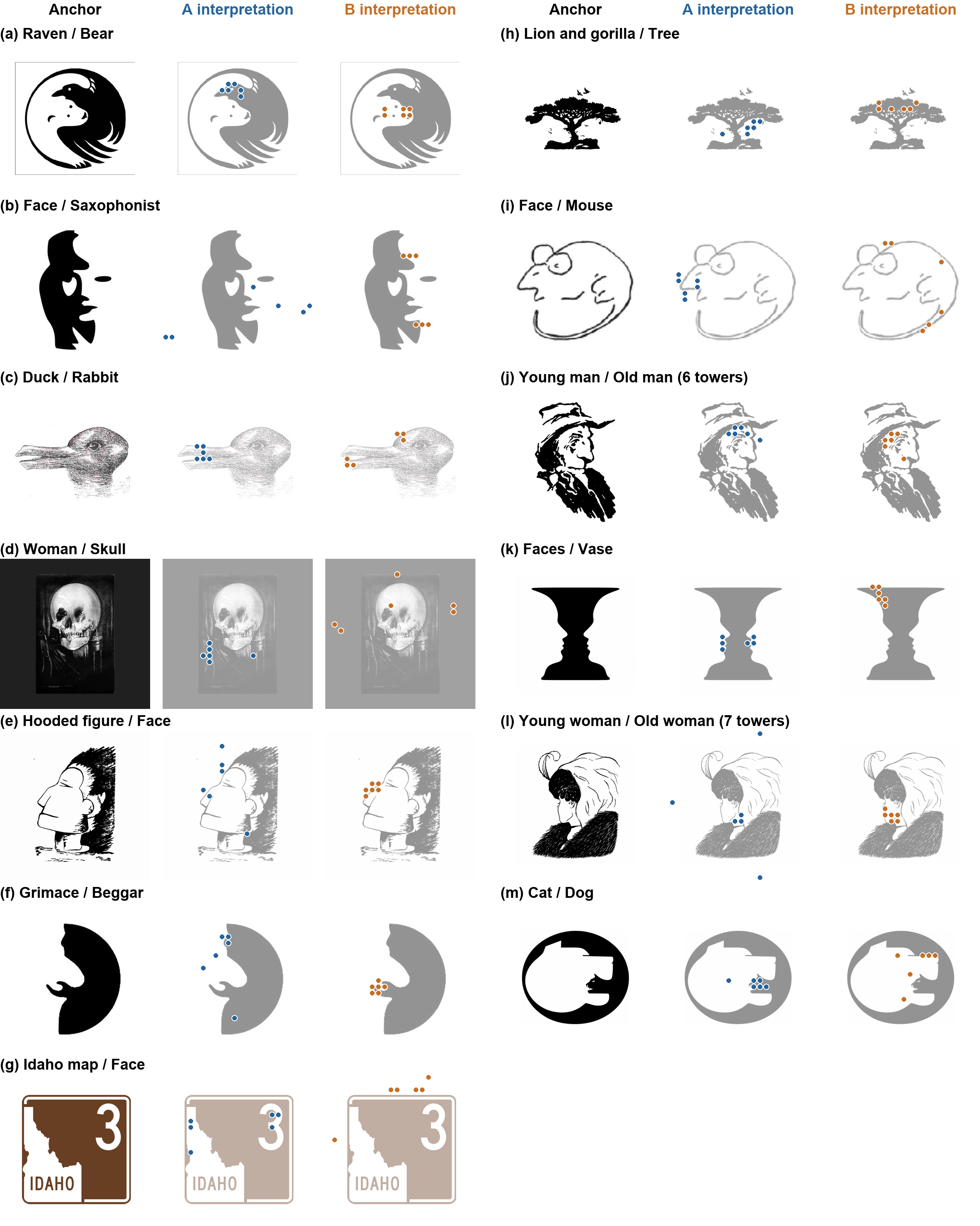}
\captionof*{figure}{Figure E2. Spatial responses of the anchor-selected Top3 features for
all 13 ambiguous anchors. Each triplet shows the anchor,
interpretation-A responses in blue, and interpretation-B responses in
orange. Backgrounds are faded to make the marked locations visible.}
\end{minipage}\par\begin{multicols}{2}

\subsection*{E.3. Generalization beyond the images used for feature
selection}

To test whether the selected features captured only regularities
specific to the original control images, we held feature identities
fixed throughout the held-out evaluation and assessed their
discriminability on independent control images. We found that, at the
middle block and the last pre-readout block, the fixed Top3 features
continued to distinguish interpretations A and B on new control images
and outperformed matched random features. Their association with the
interpretation labels thus extended beyond the images used for feature
selection.

Specifically, within each family, we used 20 control images per
interpretation to select features, estimate their means and standard
deviations, and fit the probe. We then kept the selected features and
the fitted probe fixed and evaluated how well the probe distinguished
A/B labels on 60 independent control images per interpretation. Across
the 13 families, this yielded 520 training images and 1,560 held-out
images, with the latter used only for evaluation.

To predict A/B labels from the selected feature responses, we first
represented each image as a short vector with one entry per selected
feature. For image \(i\) and feature \(j\), we compared that feature's
responses across all patches in the image. We recorded the largest
positive response as \(v_{ij}\), or zero if no patch had a positive
response. We then standardized this value using the feature's mean
\(\mu_{j}\) and sample standard deviation \(s_{j}\) on the training
controls to obtain \(u_{ij}\). To predict an interpretation from the
selected features together, the logistic regression probe multiplied
each standardized response by its learned weight, summed the weighted
responses, and added the intercept \(b\). This gave a score
\(w^{\top}u_{i} + b\) for image \(i\). A positive score favored
interpretation A, and a negative score favored interpretation B. The
sigmoid function \(\sigma\) converted the resulting score into
\(p_{i}\), the predicted probability of interpretation A.

\begin{equation}
\begin{aligned}
v_{ij} &= \max\left(0,\max_p z_j(x_i,p)\right),\\
u_{ij} &= \frac{v_{ij}-\mu_j}{s_j},\qquad
p_i = \sigma(w^\top u_i+b)
\end{aligned}\tag{E.5}
\end{equation}

To estimate the probe weights and intercept, we coded interpretations A
and B as \(y_{i} = 1\) and \(y_{i} = 0\), respectively, and minimized
the following objective over the 40 training images in each family. The
first term measures prediction error using average binary cross-entropy.
The second constrains large weights through an L2 penalty, leaving the
intercept unpenalized.

\begin{equation}
\begin{aligned}
\mathcal{L}(w,b) ={}& \frac{1}{n}\sum_{i=1}^{n}\bigl[\log(1+\exp(a_i))-y_i a_i\bigr]\\
&+\frac{\lambda}{2n}\|w\|_2^2,\\
a_i ={}& w^\top u_i+b,\quad n=40,\quad \lambda=1
\end{aligned}\tag{E.6}
\end{equation}

Starting from zero initialization, we optimized the objective using
full-batch L-BFGS-B with analytic gradients for at most 1,000
iterations. A line search determined the step size at each iteration.

To compare the discriminability of selected and random features, we
matched the random controls on both feature count and activation
frequency. For each selected feature, we counted the training images on
which it had a positive response. We then drew a feature from outside
the interpretation-associated feature pools with the closest
positive-response count. We broke ties at random and used each feature
at most once per draw. To reduce dependence on any one set of random
features, we averaged the results over ten draws.

The layerwise comparison of held-out AUROC requires accounting for
feature coverage at the first block. No features were selected at this
block in 100 of the 104 encoder--family units. The probes for these
units assigned the same score to every image and therefore had an AUROC
of 0.5. Mean held-out AUROC at the first block was 0.517 for the fixed
Top3 features and 0.507 for matched random features. The low first-block
mean thus reflected both the limited coverage of selected features and
their discriminability. At the middle block, mean held-out AUROC was
0.911 for the fixed Top3 features and 0.764 for matched random features.
At the last pre-readout block, the corresponding values were 0.995 and
0.893.

\subsection*{E.4. Predictive information beyond color and gradient
statistics}

If A and B controls differed consistently in simple image statistics,
features sensitive to those differences could distinguish the two
interpretations on the held-out images in E.3. To test whether SAE
responses provided predictive information beyond these statistics, we
first supplied the probe with color and gradient statistics, then
compared the improvements in label prediction from adding fixed SAE
responses or matched random responses. Later-layer SAE responses further
improved prediction when the probe already had access to these
statistics, and their gain exceeded that of matched random features.
Thus, later-layer SAE responses carried predictive information beyond
the measured color and gradient statistics.

Specifically, we first constructed a pixel-statistic descriptor for each
image to establish a baseline for measuring predictive gain. The
descriptor had two components. Color histograms summarized the
distribution of pixel values and thus the image's color composition.
Regional gradient-orientation histograms summarized the directions and
strengths of brightness transitions and thus the coarse distribution of
edges. These components follow established approaches to color-based
recognition \cite{swain1991color} and gradient-based shape description \cite{dalal2005histograms},
respectively.

Before computing the descriptor, we resized each image to
\(96 \times 96\). To describe color composition, we divided the
pixel-value range of each RGB channel into 12 bins and recorded the
proportion of pixels in each bin, yielding 36 color statistics across
the three channels. To describe the edge distribution, we converted the
image to grayscale and divided it into four regions. Within each region,
we accumulated gradient magnitudes into nine orientation bins spanning
\(0^{{^\circ}}\)--\(180^{{^\circ}}\) and normalized the resulting
histogram. The four regions yielded 36 gradient statistics.
Concatenating the two sets produced the 72-dimensional descriptor
\(L(x)\). Its dimensionality thus followed from the chosen bins and
regions. Its coverage was limited to these color and gradient properties
measured directly from pixels and did not extend to all low-level visual
information.

To quantify the improvement from adding features, we compared three
probe inputs using the same training and held-out images. The first used
the descriptor \(L\) alone, the second combined \(L\) with responses
\(Z\) from the fixed SAE features, and the third combined \(L\) with
responses \(R\) from matched random features. Because cross-entropy
measures prediction error, we defined gain as the reduction in held-out
cross-entropy. A positive gain indicates that adding features improved
prediction. The difference between the two gains, \(\Delta G\), measures
the additional improvement from SAE responses over matched random
responses.

\begin{equation}
\begin{aligned}
G_{SAE} &= CE(L)-CE([L,Z])\\
G_{rand} &= CE(L)-CE([L,R])\\
\Delta G &= G_{SAE}-G_{rand}
\end{aligned}\tag{E.7}
\end{equation}

The probe using pixel statistics alone achieved an AUROC of 0.947.
Because these inputs came directly from the images, the same baseline
applied across visual layers. The additional gain of SAE responses over
matched random responses, \(\Delta G\), was 0.001 at the first block,
0.099 {[}0.054, 0.153{]} at the middle block, and 0.152 {[}0.080,
0.235{]} at the last pre-readout block. Brackets give 95\%
family-bootstrap intervals. Taken together with E.3, these results show
that later-layer SAE responses distinguished interpretation labels on
new images and further improved prediction when the probe already had
access to the measured color and gradient statistics.

\end{multicols}\par\noindent\begin{minipage}{\textwidth}
\centering
\captionof*{table}{Table E1. Held-out probe performance and additional cross-entropy gain
over matched random features. AUROC values are averaged equally across
families and encoders. Low-level denotes the pixel-statistic probe.
Brackets give 95\% family-bootstrap intervals for the additional gain
ΔG.}
\small
\begin{tabular}{@{}
  >{\raggedright\arraybackslash}p{(\textwidth - 8\tabcolsep) * \real{0.1884}}
  >{\raggedright\arraybackslash}p{(\textwidth - 8\tabcolsep) * \real{0.1667}}
  >{\raggedright\arraybackslash}p{(\textwidth - 8\tabcolsep) * \real{0.1594}}
  >{\raggedright\arraybackslash}p{(\textwidth - 8\tabcolsep) * \real{0.1594}}
  >{\raggedright\arraybackslash}p{(\textwidth - 8\tabcolsep) * \real{0.3261}}@{}}
\toprule\noalign{}
\begin{minipage}[b]{\linewidth}\raggedright
\textbf{Sampled block}
\end{minipage} & \begin{minipage}[b]{\linewidth}\raggedright
\textbf{Fixed Top3 SAE}
\end{minipage} & \begin{minipage}[b]{\linewidth}\raggedright
\textbf{Random SAE}
\end{minipage} & \begin{minipage}[b]{\linewidth}\raggedright
\textbf{Low-level}
\end{minipage} & \begin{minipage}[b]{\linewidth}\raggedright
\textbf{ΔG (SAE − random)}
\end{minipage} \\
\midrule\noalign{}

First & 0.517 & 0.507 & 0.947 & 0.001 \\
Middle & 0.911 & 0.764 & 0.947 & 0.099 {[}0.054, 0.153{]} \\
Last pre-readout & 0.995 & 0.893 & 0.947 & 0.152 {[}0.080, 0.235{]} \\
\bottomrule\end{tabular}
\end{minipage}\par\begin{multicols}{2}

\end{multicols}\par\noindent\begin{minipage}{\textwidth}\centering
\centering
\includegraphics[width=\textwidth,height=0.58\textheight,keepaspectratio]{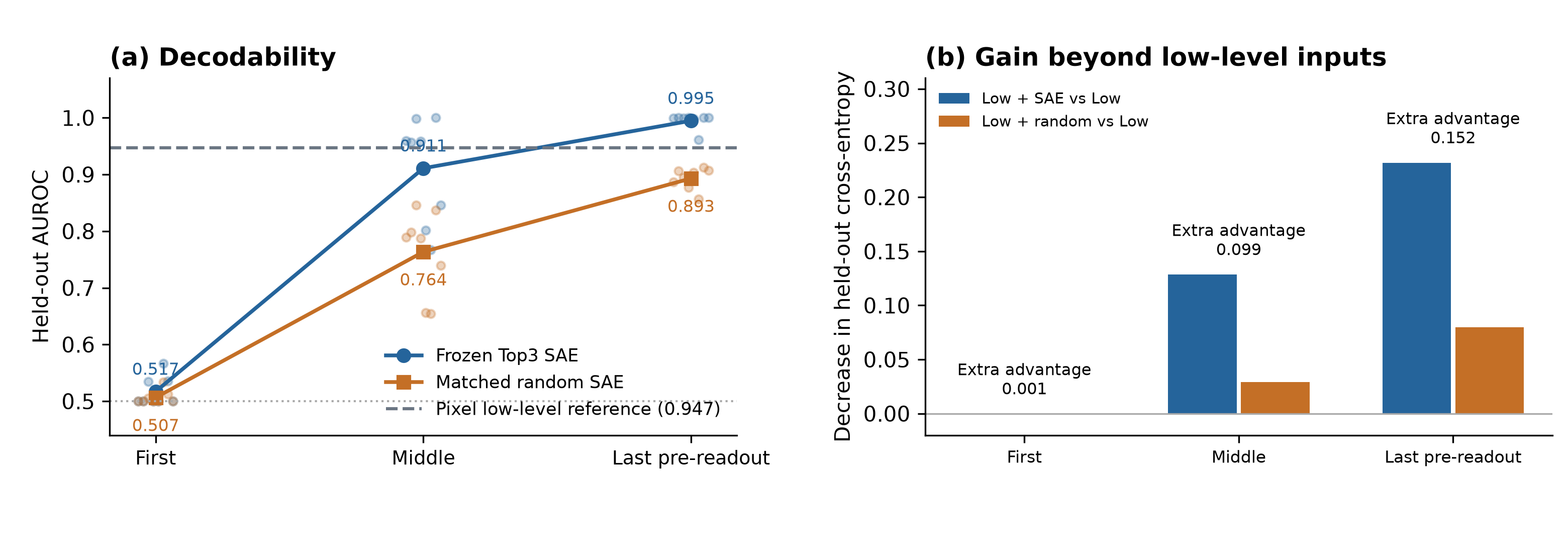}
\captionof*{figure}{Figure E3. (a) Held-out AUROC for fixed Top3 and matched random
features; the dashed line is the fixed pixel-statistic reference. (b)
Reductions in cross-entropy after adding SAE or random responses to
pixel statistics. Annotations report the additional SAE gain.}
\end{minipage}\par\begin{multicols}{2}

\subsection*{E.5. Intervention effects beyond the fitted statistical readout}

The probes in E.4 tested whether information in the representation
supported prediction of the interpretation labels. To examine whether
changes in the model's response after editing the representation
depended on changes in the measured color and gradient information, we
made two comparisons. First, we compared SAE steering with targeted
statistical steering, which edited the hidden representation in a
direction that increased the statistical probe's score for the target
interpretation. Second, we repeated SAE steering after removing the
component that changed the fitted descriptors. SAE steering had a larger
effect on the model's response than targeted statistical steering, and
most of the SAE effect remained after this component was removed. These
results support a contribution beyond the measured color and gradient
statistics and their fitted linear readout.

Specifically, both comparisons first required a way to determine how
changes in the hidden representation affected the statistical readout.
The descriptor in E.4 was computed directly from the input image and
could not itself specify a hidden-space editing direction. We therefore
trained a predictor to estimate the descriptor from the model's existing
hidden representation. For the first comparison, connecting the
predictor to the fixed statistical probe allowed us to determine how to
edit the hidden representation to increase the probe's score for the
target interpretation. For the second, the predictor itself identified
the component of an SAE edit that changed the predicted descriptors,
allowing us to remove that component.

We fitted a descriptor predictor separately for each encoder and layer.
For each image, we averaged its patch representations into a single
\(d\)-dimensional hidden vector and paired that vector with the 72
descriptor values computed directly from the same image. The training
inputs thus comprised 520 rows of hidden vectors, and the training
targets comprised 520 corresponding rows of descriptors. We standardized
the inputs and targets using their respective training-set means and
standard deviations to obtain \(\overset{\sim }{H}\) and \(\overset{\sim }{L}\),
then fitted a ridge regression with weight matrix \(B\) and intercept
\(c\). The weights \(B\) combined hidden channels to predict each
descriptor. The first term in the objective measures prediction error,
and the second constrains large weights, leaving the intercept \(c\)
unpenalized. We trained the predictor on frozen representations, keeping
the VLM weights fixed throughout.

\begin{equation}
\min_{B,c}\|\overset{\sim}{L} - \overset{\sim}{H}B^{\top} - \mathbf{1}c^{\top}\|_{F}^{2} + 100\| B\|_{F}^{2}\tag{E.8}
\end{equation}

To establish the scope of the controls, we assessed how much descriptor
variation the predictor recovered and how much A/B predictive
information its outputs retained. We averaged held-out \(R^{2}\) over
descriptors within each encoder--layer combination. Across the 16
combinations, these means ranged from 0.459 to 0.571. When passed
through the fixed statistical probes, the predicted descriptors yielded
AUROCs of 0.961--0.992. Thus, although the predictor recovered only part
of the variation in the descriptors, its outputs retained substantial
predictive information about A/B labels. Both controls below apply to
this fitted linear component.

The first comparison tested whether strengthening the statistical
probe's evidence for the target interpretation produced an effect
comparable to SAE steering. To construct the targeted statistical
intervention, we used the connected predictor and probe to compute the
statistical score for interpretation A, \(a_{stat}(\overline{h})\), from
the mean hidden vector \(\overline{h}\). The gradient \(q\) of this
score gave the hidden-space direction in which the score increased most
rapidly. We divided the gradient by its L2 norm, used the resulting unit
direction when targeting A and its opposite when targeting B, and then
applied the prescribed intervention magnitude.

\begin{equation}
q = \nabla_{\overline{h}}a_{stat}(\overline{h}),{\ \ \ d}_{stat,s} = t_{s}\frac{q}{\left\| q \right\|_{2}},{\ \ \ t}_{A} = + 1,t_{B} = - 1\tag{E.9}
\end{equation}

We implemented the statistical control when the family-specific proxy
AUROC was at least 0.65. To make the interventions comparable, the
targeted statistical and SAE edits used the same patch mask and the same
per-patch L2 magnitude. Every targeted statistical edit that we
implemented moved the proxy score toward its target.

SAE steering adjusts activations in a visual layer while the input image
and model weights stay fixed. The same adjustment can also change the
color and gradient values predicted from those activations. We therefore
asked whether the model would still favor the target interpretation if
we removed the part of the adjustment that changed the predictor's
output. The fitted matrix C tells us how the predicted values change for
any adjustment δ to the hidden activations: the predicted change is Cδ.
We removed the component detected by C and kept the remainder. This
operation is the projection used in the second comparison.

For example, suppose the predictor reads only the first of two hidden
channels. An adjustment of (3, 4) increases the first channel by 3 and
the second by 4. Projection removes the change to the first channel and
leaves (0, 4), so the predictor gives the same value as before the
intervention. The remaining adjustment has four-fifths of the original
length (4/5 = 0.8). We then rescale it to (0, 5). Both (3, 4) and (0, 5)
have an L2 length of 5, so we can compare their effects on the model's
response at the same intervention strength.

In the fitted predictor, each descriptor depended on a combination of
many hidden channels. To identify the directions detected by \(C\), we
computed its singular value decomposition and retained the directions
associated with singular values of at least
\(\max(10^{- 6}\sigma_{1},10^{- 9})\) as the columns of \(V_{r}\). To
remove the components of the original SAE direction \(d\) along these
orthogonal directions, we applied the projection matrix \(P_{\bot}\) to
\(d\), then normalized the remaining vector to obtain the intervention
direction \(d_{\bot}\).

\begin{equation}
C = U\Sigma V^{\top},{\ \ \ P}_{\bot} = I - V_{r}V_{r}^{\top},{\ \ \ d}_{\bot} = \frac{P_{\bot}d}{\left\| P_{\bot}d \right\|_{2}}\tag{E.10}
\end{equation}

The resulting direction satisfies \(Cd_{\bot} \approx 0\), so an edit
along this direction produces little change in the fitted descriptors.
To control for effects introduced by projection itself, we applied the
same projection and normalization to the random directions.

\end{multicols}\par\noindent\begin{minipage}{\textwidth}
\centering
\captionof*{table}{Table E2. Direction-adjusted outcomes at α = 4, averaged within each
model--family pair. Mean e is the mean direction-adjusted effect. DC is
direction consistency, the percentage of the 103 evaluable model--family
pairs with a positive mean effect. Low-level denotes targeted
statistical steering.}
\small
\begin{tabular}{@{}
  >{\raggedright\arraybackslash}p{(\textwidth - 6\tabcolsep) * \real{0.3043}}
  >{\raggedright\arraybackslash}p{(\textwidth - 6\tabcolsep) * \real{0.1957}}
  >{\raggedright\arraybackslash}p{(\textwidth - 6\tabcolsep) * \real{0.2971}}
  >{\raggedright\arraybackslash}p{(\textwidth - 6\tabcolsep) * \real{0.2029}}@{}}
\toprule\noalign{}
\begin{minipage}[b]{\linewidth}\raggedright
\textbf{Arm}
\end{minipage} & \begin{minipage}[b]{\linewidth}\raggedright
\textbf{Mean e}
\end{minipage} & \begin{minipage}[b]{\linewidth}\raggedright
\textbf{Positive pairs}
\end{minipage} & \begin{minipage}[b]{\linewidth}\raggedright
\textbf{DC}
\end{minipage} \\
\midrule\noalign{}

SAE & +0.116 & 73/103 & 70.9\% \\
Low-level & +0.0035 & 53/103 & 51.5\% \\
Random & −0.024 & 44/103 & 42.7\% \\
Projected SAE & +0.112 & 74/103 & 71.8\% \\
Projected random & −0.024 & 47/103 & 45.6\% \\
\bottomrule\end{tabular}
\end{minipage}\par\begin{multicols}{2}

Across the two comparisons, each active encoder--family--layer--target
unit included one SAE direction, one targeted statistical direction, and
ten random directions, together with the projected SAE direction and
projections of those same ten random directions. Using ten random
directions reduced dependence on any single draw. Across the two
intervention magnitudes, \(\alpha \in \{ 1,4\}\), the 341 active units
yielded 15,686 interventions. Ten additional units had selected features
but no positive patch mask and contributed zero effects. A further 65
units had no selected features and were unavailable for evaluation. This
left 103 of the 104 model--family pairs evaluable.

To summarize the effects of the interventions on model responses, we
measured effect magnitude and direction consistency separately. Mean
effect measured how much the model's preference shifted toward the
target. Direction consistency (DC) measured the proportion of
model--family pairs whose average shift favored the target. For random
directions, we first averaged over the ten draws. For each intervention
condition, we then averaged over the available layers \(\ell \)
and target sides \(s\) within each model--family pair \(g\) to obtain
\({\overline{e}}_{g}\). Pairs with a zero mean remained in the
denominator for DC and did not count as positive. We obtained confidence
intervals by resampling whole families as described in E.1.

\begin{equation}
{\overline{e}}_{g} = {mean}_{\ell ,s}e_{g,\ell ,s},\ \ \ DC = \frac{1}{G}\sum_{g = 1}^{G}{\mathbf{1}\lbrack}{\overline{e}}_{g} > 0\rbrack,\ \ \ G = 103\tag{E.11}
\end{equation}

In the first comparison, at \(\alpha = 4\), SAE steering produced a mean
effect of +0.116 with a DC of 70.9\%. The corresponding values were
+0.0035 and 51.5\% for targeted statistical steering and −0.024 and
42.7\% for random steering. The paired SAE-minus-statistical effect
difference was 0.112 {[}0.072, 0.155{]}. In the second comparison at the
same magnitude, projected SAE steering still produced a mean effect of
+0.112 with a DC of 71.8\%. The corresponding values for projected
random directions were −0.024 and 45.6\%. The paired
projected-SAE-minus-projected-random difference was 0.136 {[}0.087,
0.182{]}. The 95\% family-bootstrap intervals for both paired
differences lay entirely above zero.

Figure E4 showed that SAE steering still shifted model responses toward
the target interpretation after projection. We therefore checked whether
projection had reduced the change in the predicted color and gradient
statistics as intended. For each intervention, we used the observed
change in mean hidden-layer activations to calculate how much the
predicted statistics changed, first for the original SAE direction and
then for its projected direction. We measured each change by its L2
norm. Dividing the value after projection by the value before projection
gave ρ, the fraction of the original change that remained (Eq. E.12).

\end{multicols}\par\noindent\begin{minipage}{\textwidth}\centering
\centering
\includegraphics[width=\textwidth,height=0.58\textheight,keepaspectratio]{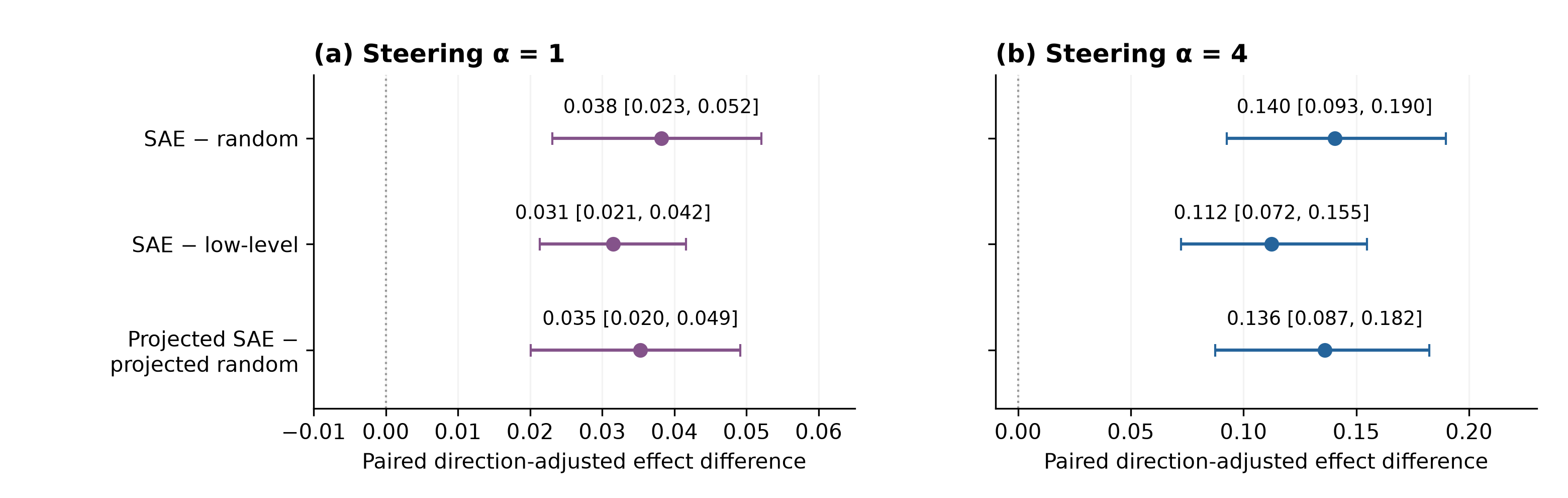}
\captionof*{figure}{Figure E4. Paired direction-adjusted effect differences between SAE and
matched controls at α = 1 and α = 4. Points and bars show mean
differences and 95\% family-bootstrap intervals.}
\end{minipage}\par\begin{multicols}{2}

\begin{equation}
\rho = \frac{\left\| {\overline{h}}_{proj} \right\|_{2}}{\left\| {\overline{h}}_{SAE} \right\|_{2}}\tag{E.12}
\end{equation}

Across the 682 interventions, the median ratio was 0.13\%: in half of
the interventions, the predicted color and gradient values changed by at
most 0.13\% as much after projection as before. The 95th percentile was
0.87\%, and the maximum was 6.17\% (Fig. E5a). Yet even before
rescaling, the adjustment to hidden activations retained a median of
96.7\% of its original size (Fig. E5b). At the same intervention
strength (α = 4), the mean shift in model preference toward the target
was +0.116 before projection and +0.112 after projection (Table E2).
Thus, the SAE identified directions along which changes in visual-layer
activations still shifted the model's interpretation even when the
fitted predictor registered little change in color and gradient
statistics.

\end{multicols}\par\noindent\begin{minipage}{\textwidth}\centering
\centering
\includegraphics[width=\textwidth,height=0.58\textheight,keepaspectratio]{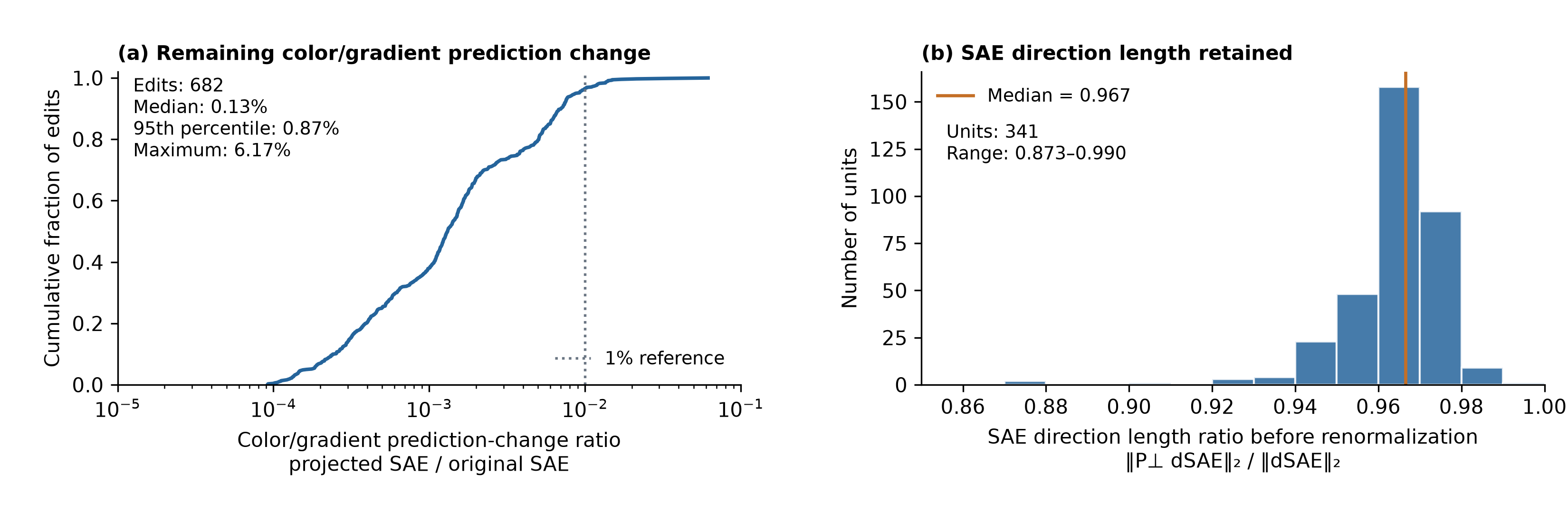}
\captionof*{figure}{Figure E5. How projection affected the predicted image statistics and
the size of the intervention. (a) For each of 682 active interventions,
the horizontal axis shows the change in predicted color and gradient
statistics after projection divided by the change before projection, on
a logarithmic scale. The curve gives the fraction of interventions at or
below each ratio. The gray dotted line marks 1\%. Cases with no active
patches had zero change under both conditions and hence no defined
ratio. (b) Blue bars count encoder--family--layer--target units by the
fraction of the original adjustment to hidden activations retained
before rescaling. The orange line marks the median across 341 units
(96.7\%).}
\end{minipage}\par\begin{multicols}{2}

\end{multicols}
\end{document}